\documentclass[10pt,twocolumn]{article}
\usepackage[a4paper,margin=19mm,columnsep=6mm]{geometry}
\usepackage{mathptmx,amsmath,amssymb,booktabs,tabularx,array,graphicx,tikz,adjustbox,microtype,natbib,xcolor,hyperref}
\usetikzlibrary{positioning,arrows.meta,calc,shapes.geometric}
\definecolor{navy}{HTML}{183B56}\definecolor{teal}{HTML}{008B80}\definecolor{purple}{HTML}{7855A5}\definecolor{gold}{HTML}{B17D25}
\hypersetup{colorlinks=true,linkcolor=navy,citecolor=navy,urlcolor=teal}
\newcolumntype{Y}{>{\raggedright\arraybackslash}X}

\title{\textbf{Physical AI through Touch: From Embodied Perception and Learning to Foundation and World Models for Robotic Manipulation}}
\author{Mohsen Kaboli\\\small RoboTac Lab, Eindhoven University of Technology, Eindhoven, The Netherlands\\\small BMW Group, Munich, Germany\\\small \texttt{m.kaboli@tue.nl}}
\date{}
\begin{document}
\maketitle
\begin{abstract}
Robotic manipulation requires the acquisition and regulation of physical interactions under uncertainty. This review develops an interaction-centric perspective on Physical AI in which tactile observations are generated by embodied actions, rather than treated as independent measurements of object identity. We connect contact mechanics and heterogeneous sensing with physical observability, interactive and predictive perception, sensorimotor learning, grasping, dexterous manipulation, foundation models and world models. We distinguish transferable representations from transferable policies, sensory forecasting from predictive physical reasoning, and sensor-instance transfer from cross-technology generalization. Optical tactile sensors provide rich local deformation measurements but do not universally satisfy the bandwidth, coverage, morphology and resource requirements of manipulation. We propose a multidimensional taxonomy and an evidence-oriented evaluation protocol for active physical inference, task performance, adaptation and deployment. The central objective is to enable embodied agents to deliberately acquire missing physical information, anticipate the consequences of candidate actions and regulate contact safely across objects, tasks and embodiments.
\end{abstract}
\section{Introduction}
A robot manipulating an unfamiliar object faces a coupled problem of knowledge acquisition and physical execution. The contact that reveals whether an object is compliant, slippery or unstable also changes the object and the sensing interface. An action can consequently improve knowledge, advance a task, or cause irreversible damage. This coupling is central to Physical AI, understood here as intelligent systems operating under physical constraints, and embodied AI, understood as intelligence shaped by the interaction between morphology, sensing, action and experience. These are working definitions, not mutually exclusive research fields.

The review of tactile information by \citet{K14} established the perception--action relationship as a central organizing principle. More recently, \citet{nazari} surveyed representation learning, tactile-conditioned policies, foundation models, predictive control and transfer. Their survey recognizes action dependence and proposes active touch as a direction for future models. The present article develops that idea as an organizing principle throughout the review, connecting it to established active perception research rather than treating it solely as an emerging direction. The distinction matters: an encoder may recognize a contact image while failing to predict how changing a grip will alter frictional stability.

Three questions guide the synthesis. First, what can a robot learn about the world through feasible interactions and heterogeneous sensors? Second, how can the acquired knowledge support robust grasping and manipulation? Third, what evidence is necessary to establish that a foundation or world model generalizes physical knowledge rather than reproducing correlations from training data? Our contributions are a physical observability framework, an orthogonal classification of learning and control methods, and a proposed evaluation protocol linking model predictions to real manipulation outcomes.
\subsection{Conceptual position and relationship to prior surveys}
Physical AI is used throughout this article as a working description of intelligent agents whose decisions have material consequences and are constrained by mechanics, available energy, sensing and safety. Embodied AI concerns the dependence of intelligent behavior on the agent's body and its coupling to an environment. The two perspectives overlap substantially in robotics; neither requires a particular neural architecture, nor does either imply that all behavior must be learned. The interaction-centered treatment complements the discussions of manipulation by \citet{billard,kroemer,cui}, human tactile coding by \citet{johansson}, and the recent outlook of \citet{luo,lepora}. The hierarchy of raw, contact, object and action information in \citet{K14} remains relevant, but predictive learning introduces an additional question: what aspects of an internal representation support decisions about interventions not yet executed?

A useful organizing distinction is between perception \emph{of} interaction and perception \emph{through} interaction. The former estimates the ongoing contact state; the latter acquires evidence by deliberately changing the state. Both support manipulation, but optimizing one does not necessarily optimize the other. The distinction between action-dependent observations and active action selection is equally important. A robot can record touch generated during a fixed task trajectory without choosing actions for information. The present review makes both concepts explicit in a common belief-space framework, treats perception as part of the task rather than a preprocessing stage, and examines physical modeling, semantic abstraction, policy generation and feedback regulation separately.

\begin{table*}[t]\centering\caption{Complementary scopes of representative surveys and the present synthesis. The entries describe thematic emphasis, not a ranking of review quality.}\small
\begin{tabularx}{\textwidth}{p{31mm}p{33mm}YY}\toprule Work & Organizing perspective & Established contribution or scope & Extension pursued here\\\midrule
\citet{dahiya} & Sensor physiology and engineering & Transduction and robotic skin, from fingertips to body & Couple hardware selection to action-dependent physical observability\\
\citet{bohg} & Interactive perception & Information generated through physical interaction & Tactile-specific inverse problems and embodied predictive learning\\
\citet{K14} & Hierarchy of tactile information & Raw, contact, object and action levels & Add dynamics, information-seeking decisions and transferable physical models\\
\citet{kroemer} & Robot learning for manipulation & Representations, algorithms and learning problems & Ground learning in heterogeneous sensing and contact physics\\
\citet{K33} & Tactile data representation & Representation of tactile measurements & Connect representations to interventions, physical invariance and control utility\\
\citet{nazari} & Tactile-guided skill learning & Encoders, policies, foundation and world models, control and transfer & Integrate established interactive perception, sensor diversity, explicit evidence taxonomy and task-centered evaluation\\\bottomrule
\end{tabularx}\end{table*}

\section{Scope and evidence methodology}
This is a critical narrative review, not a systematic review or meta-analysis. The initial corpus comprises the supplied 2014--2026 publication inventory, the October 2026 survey by \citet{nazari}, and selected foundational works. Earlier research is included where required to explain contact mechanics, active sensing and control. The corpus is not an exhaustive search of bibliographic databases. Individual studies mentioned through the 2026 survey are treated as secondary-source evidence unless independently checked. No pooled effect sizes or claims of comprehensive retrieval are made. The companion audit distinguishes supplied metadata, secondary-source records and outstanding primary-source checks. A reproducible extension would query IEEE Xplore, Scopus, Web of Science, arXiv and robotics conference proceedings using combinations of tactile, haptic, interaction, grasping, manipulation, active perception, foundation model and world model; screen title and abstract, then full text; deduplicate versions; and record sensor, embodiment, task and evaluation protocol. This is a recommended future screening procedure, not one claimed to have been executed.
\subsection{Evidence levels and reporting protocol}
We distinguish three evidence sources: primary publisher or author records inspected for this draft; bibliographic and methodological descriptions from the uploaded review; and the author's supplied publication inventory. The second and third sources are valuable for coverage but cannot substitute for checking each original paper before publication. When a numerical value is drawn from the uploaded review rather than a primary paper, this is explicitly stated. Manuscripts whose publicly verified version is a preprint are not presented as journal articles. The comparison tables are descriptive, not a statistical meta-analysis. The bibliographic supplement records provenance and missing verification; the scope audit records exclusions and duplicated conference records.

A full systematic review would require a registered search protocol and a reproducible extraction form. In particular, study inclusion should not depend on use of a fashionable model family, an optical sensor, or a positive result. Eligibility should include experiments or theory on robotic tactile sensing, physical inference, contact-rich learning, predictive models and manipulation. Methodological papers without a tactile experiment may be included for foundations but must not be counted as tactile manipulation evidence. Exclude human-only clinical haptics, unrelated biosensing and work without a meaningful connection to the stated questions. Report the date and databases searched, duplicate handling, numbers at each screening stage and explicit reasons for full-text exclusion. For each experiment, extract task, robot, sensor family, sensor placement, observation bandwidth, action space, training supervision, trial count, test split, baseline, uncertainty, and availability of data and code. As a draft narrative synthesis, the present work has not completed that systematic procedure.

\section{Physical foundations: action-dependent observability}
Let the latent state $s_t=(q_t,x_t,c_t,\theta_t)$ include robot configuration, object configuration, contact mode and physical parameters. Let $m$ describe sensor morphology and calibration, and $a_t$ denote a command. A generative model is
\begin{align}
s_{t+1}&\sim p(s_{t+1}\mid s_t,a_t),\\
y_{t+1}&\sim p_m(y_{t+1}\mid s_{t+1},a_t,h_t),
\end{align}
where $h_t$ summarizes relevant history, including hysteresis and sensor deformation. If the state is sufficiently augmented, the action and history dependence can be absorbed into the state; the explicit notation emphasizes experimental conditions. In a partially observable formulation the posterior is updated using the transition and observation likelihood. The robot's belief, rather than a single tactile frame, is the appropriate decision variable.

A key distinction is between sensitivity and identifiability. A sensor can respond to variations in stiffness while being unable to distinguish stiffness from contact area, indentation or sensor compliance. For a local Gaussian observation model with fixed covariance $R$, the Fisher information for parameters $\theta$ is approximately $J^\top R^{-1}J$, where $J=\partial \mathbb E[y\mid\theta,a]/\partial\theta$. Rank deficiency indicates locally unobservable directions under the assumed model. Changing actions can alter the rank and conditioning of the accumulated information. This motivates deliberate excitation, rather than indiscriminate data accumulation.
\begin{figure*}[t]\centering\begin{adjustbox}{max width=\textwidth}\begin{tikzpicture}[font=\small,block/.style={draw=navy,rounded corners=2pt,minimum width=31mm,minimum height=12mm,align=center,fill=navy!5},arr/.style={-{Stealth[length=2mm]},thick,draw=navy}]
\node[block] (a) {Embodied\\action};
\node[block,right=8mm of a] (b) {Physical\\contact};
\node[block,right=8mm of b] (c) {Heterogeneous\\measurements};
\node[block,right=8mm of c] (d) {Updated\\physical belief};
\draw[arr] (a.east)--(b.west);\draw[arr] (b.east)--(c.west);\draw[arr] (c.east)--(d.west);
\draw[arr,teal] (d.south)--++(0,-8mm)-| (a.south);
\node[font=\footnotesize,fill=white] at ($(b.south)!0.5!(c.south)+(0,-8mm)$) {Information-guided feedback};
\node[above=3mm of b,font=\footnotesize] {Object state and properties};
\node[above=3mm of c,font=\footnotesize] {Sensor mechanics and history};
\end{tikzpicture}\end{adjustbox}\caption{Original conceptual schematic of action-dependent sensing. Actions change both object state and the sensing interface; inferred physical knowledge is conditional on the interaction protocol. No experimental data are depicted.}\end{figure*}
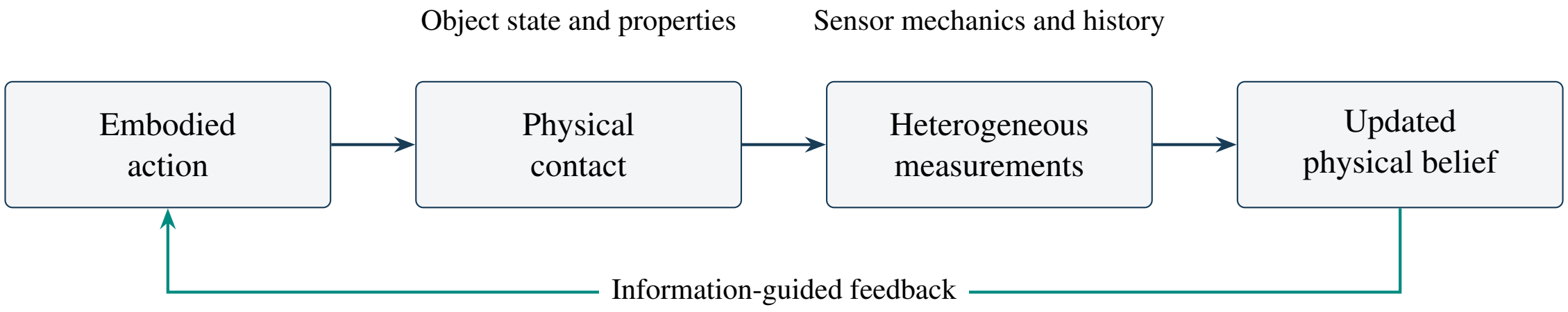
\subsection{Embodied contact as an inverse problem}
Consider an object with unknown physical parameters $\theta$, a robot with configuration $q$, and a sensor interface with constitutive parameters $\eta$. The contact configuration is governed jointly by the robot, object and environment. A more explicit decomposition separates physical state transition from measurement:
\begin{align}
(x_{t+1},c_{t+1})&\sim F(x_t,c_t,q_t,a_t,\theta),\\
\xi_{t+1}&=C(c_{t+1},q_{t+1},\eta),\\
y_{t+1}&=T_m(\xi_{t+1})+\epsilon_{t+1}.
\end{align}
Here $C$ denotes mechanical coupling and $T_m$ the transduction mechanism. The intermediate field $\xi$ could include pressure, deformation, temperature or vibration. In an optical sensor, transduction yields an image of a mechanically deformed surface; in a capacitive array, it yields changes in capacitance; in a magnetic skin, a field variation. The physical object is not observed directly. The distinction is important because changing sensor compliance can modify the physical interaction before transduction, so domain adaptation that corrects appearance alone cannot necessarily compensate for a change in mechanics.

The sensor and controller jointly define feasible experiments. An action that presses a contact patch at several force levels can help estimate effective stiffness; an identical indentation recorded at a single load cannot separate object deformation from pad deformation. A repeated sliding action at the same speed supplies little new information about velocity dependence. If the measured signal is the aggregate wrist wrench, distinct contact arrangements may produce identical net readings. A foundation model cannot eliminate these structural ambiguities merely by memorizing a larger training set. Prior knowledge can reduce uncertainty but may not identify the correct state for an unfamiliar instance.

For a simplified spring model with sensor stiffness $k_s$ and object stiffness $k_o$, the total indentation $d$ and force $F$ satisfy
\begin{equation}
 d=F/k_s+F/k_o,\qquad k_{\rm eff}=\frac{k_sk_o}{k_s+k_o}.
\end{equation}
An observation of $k_{\rm eff}$ alone does not determine $k_o$ without information about $k_s$. This example is not a general contact law; it illustrates the confounding introduced by the compliant interface. Similar ambiguities arise for viscoelasticity, thermal transfer, friction and shear. Estimating a material's Young's modulus from a tactile image requires assumptions about geometry, stress, strain and boundary conditions. A model may correctly classify hardness categories without identifying modulus in physical units. The distinction between operational effective properties and intrinsic material constants must be preserved in dataset annotation and benchmark design.

\subsection{Observability over action sequences}
For a sequence of experiments $A=(a_0,\ldots,a_{T-1})$, define a sensitivity matrix $J_A$ by stacking the derivatives of the expected observations with respect to the unknown parameters. Under independent Gaussian measurement errors, the accumulated Fisher information is
\begin{equation}
\mathcal I_A(\theta)=\sum_{t=1}^{T}J_t^\top R_t^{-1}J_t.
\end{equation}
When observations are correlated, the stacked covariance must be used instead. The eigenvectors with small eigenvalues identify combinations of parameters poorly constrained by the chosen actions. An experiment design can maximize $\log\det(\mathcal I_A+\epsilon I)$ or minimize a weighted posterior covariance, subject to physical feasibility. However, local sensitivity alone is insufficient in the presence of multiple contact modes or disconnected posterior hypotheses. For such cases, particle filters, mixture beliefs or ensembles may represent ambiguity better than a single covariance.

\begin{figure*}[t]\centering\begin{tikzpicture}[font=\small, x=1cm,y=1cm, box/.style={rounded corners=2pt,draw=navy!75,fill=navy!4,align=center,minimum height=12mm,text width=30mm,inner sep=3pt}, arr/.style={-{Stealth[length=2mm]},draw=navy!75,thick,shorten >=1pt,shorten <=1pt}, lab/.style={font=\footnotesize,align=center}, panel/.style={draw=navy!25,rounded corners=3pt,fill=navy!2}]

\foreach \x/\ttl in {0/Repeated excitation,8/Complementary excitation}{
\begin{scope}[shift={(\x,0)}]
\draw[panel] (-.5,-.55) rectangle (6.7,4.6);
\node[font=\bfseries] at (3.1,4.25) {\ttl};
\draw[arr] (1,1)--(5.5,1) node[right] {$\theta_1$};
\draw[arr] (1,1)--(1,3.8) node[above] {$\theta_2$};
\end{scope}}
\begin{scope}\clip (1.1,1.1) rectangle (5.3,3.65);
\fill[teal!18] (1,3.6)--(1.7,3.6)--(5.5,1.1)--(4.7,1.1)--cycle;
\draw[teal,thick] (1,3.6)--(4.7,1.1);\draw[teal,thick] (1.7,3.6)--(5.5,1.1);
\end{scope}
\begin{scope}[shift={(8,0)}]\clip (1.1,1.1) rectangle (5.3,3.65);
\fill[teal!18] (1,3.6)--(1.7,3.6)--(5.5,1.1)--(4.7,1.1)--cycle;
\fill[gold!22] (1,1.1)--(1.8,1.1)--(5.5,3.65)--(4.7,3.65)--cycle;
\draw[teal,thick] (1,3.6)--(4.7,1.1);\draw[teal,thick] (1.7,3.6)--(5.5,1.1);
\draw[gold,thick] (1,1.1)--(4.7,3.65);\draw[gold,thick] (1.8,1.1)--(5.5,3.65);
\fill[navy] (3.25,2.38) circle (2pt);
\end{scope}
\node[lab] at (3.1,.35) {$a=(1,1)$ twice; rank one};
\node[lab] at (11.1,.35) {$a=(1,1),(1,-1)$; rank two};
\node[lab] at (3.1,-.15) {One unconstrained parameter direction};
\node[lab] at (11.1,-.15) {Both directions constrained};
\end{tikzpicture}\caption{Analytical illustration of action-dependent identifiability using a two-parameter linear observation model with unit noise variance. Repeating one action reduces uncertainty in only one direction; complementary excitation resolves the two parameters in the idealized model. This is a theoretical illustration, not empirical sensor data.}\label{fig:ident}\end{figure*}
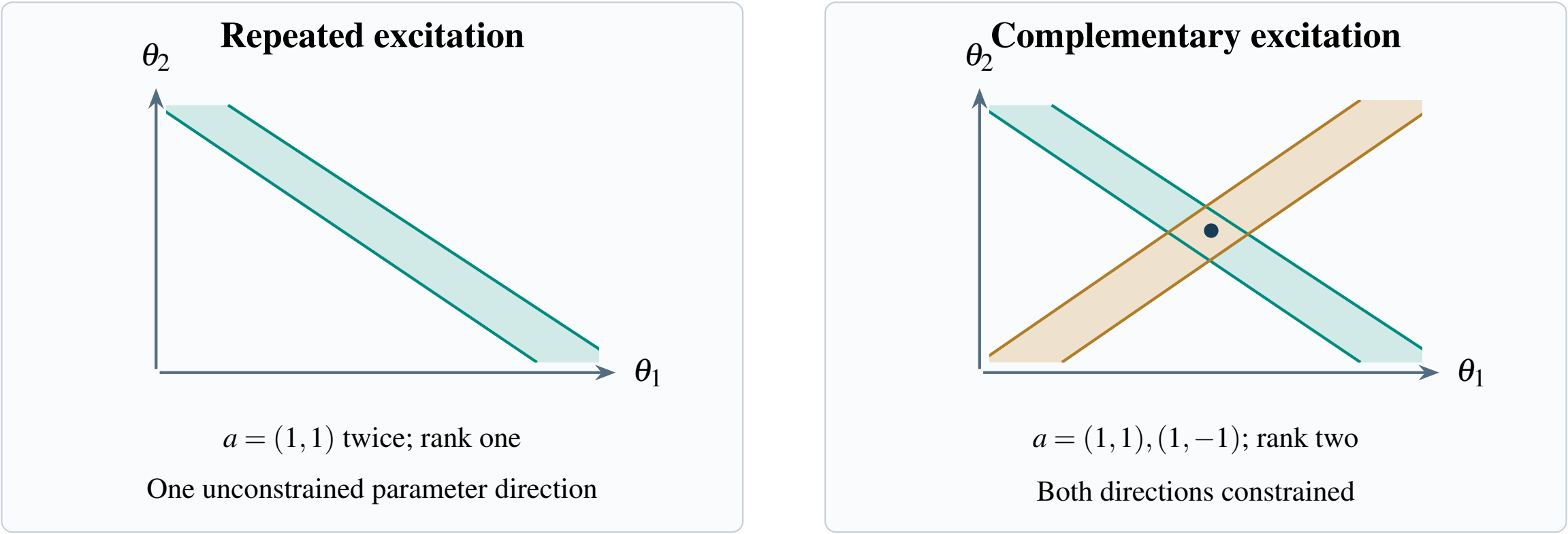

The example in Fig.~\ref{fig:ident} uses a purely illustrative linear model $y=a_1\theta_1+a_2\theta_2$ with unit noise variance. Repeatedly applying $a=(1,1)$ yields a rank-one information matrix. Adding an independent direction $a=(1,-1)$ yields full rank. The example makes clear why effective dataset scale should count distinct, informative interaction conditions rather than the number of frames alone. In real contact, informative actions can also be infeasible, expensive or destructive. Experiment selection must respect these limits.

\subsection{From observations to beliefs}
A partially observable Markov decision process \citep{kaelbling} provides a useful abstraction when the complete physical state cannot be sensed at every instant. With known executed action $a_t$, the Bayesian filtering update is
\begin{align}
\bar b_{t+1}(s')&=\int p(s'\mid s,a_t)b_t(s)\,ds,\\
b_{t+1}(s')&=\frac{p(y_{t+1}\mid s',a_t)\bar b_{t+1}(s')}{\int p(y_{t+1}\mid u,a_t)\bar b_{t+1}(u)\,du}.
\end{align}
An observation may be missing, saturated or asynchronous; the likelihood must reflect this. Estimation can be performed analytically in restricted regimes, using recursive Bayesian filters, or learned in a recurrent or latent state-space model. A learned model can also approximate an implicit belief, but a deterministic hidden vector does not by itself establish calibrated uncertainty. In particular, the distinction between aleatoric uncertainty arising from noisy, ambiguous measurements and epistemic uncertainty arising from insufficient model knowledge has consequences for action selection. A repeated probe may average measurement noise; a new action may be required to resolve ambiguity; a new sensor or prior calibration may be required to identify an out-of-distribution condition.

The distinction also matters for active inference and predictive coding terminology. In this review, predictive perception means using action-conditioned predictions and prediction errors for inference and action selection. It is not automatically equivalent to a specific neuroscientific predictive-coding theory or variational free-energy formulation. Claims of equivalence require a precise objective and inference scheme.

\section{Sensing technologies and task-dependent design}
Optical tactile sensors infer surface deformation through imaging. They can provide detailed local geometry and marker motion, making them particularly attractive for contact localization, surface following and precision manipulation. Force estimates nevertheless depend on calibration, material response and boundary conditions. Optical packaging, illumination, frame acquisition, processing latency and elastomer maintenance can constrain other tasks. These constraints differ across devices and cannot be generalized to every optical design.

Capacitive and resistive arrays can support thin, conformable and distributed sensing, but electrode coupling, hysteresis, drift, multiplexing and mechanical cross-talk require attention. Magnetic elastomer sensors provide compact deformation measurements but may be affected by external fields and calibration variability. Piezoelectric sensors are attractive for dynamic events and vibration, but conventional piezoelectric transduction is not well suited to sustained static loads without complementary sensing. A wrist force/torque sensor measures aggregate wrench, not the distribution of simultaneous local contacts. Multimodal skin can combine complementary information at the cost of integration complexity. Materials, mechanical design and distributed sensing are discussed in \citet{K05,K18,K32}.

The appropriate comparison is not pixel count versus taxel count. It is the expected reduction of uncertainty and manipulation risk per unit of sensing, compute, maintenance and time. A low-dimensional fast slip signal may be preferable to a detailed image for a stabilizing reflex, while a dense local geometry map may be essential for pose correction. Sensor selection must therefore precede architectural choices.
\begin{table*}[t]\centering\caption{Qualitative sensor selection guide. Entries describe typical design trade-offs, not universal hardware specifications or measured rankings.}\small
\begin{tabularx}{\textwidth}{p{26mm}YYY}\toprule Technology & Information emphasis & Suitable applications & Design-dependent limitation\\\midrule
Optical elastomer & Local shape and deformation & Precision alignment, surface tracking & Packaging, latency, wear, force calibration\\
Capacitive/resistive arrays & Spatial loading & Distributed grasping, skin & Drift, cross-talk, wiring\\
Magnetic elastomer & Local deformation and directional loading & Compact fingertips & Field interference, calibration\\
Piezoelectric & Dynamic loading and vibration & Contact transitions, texture & Static-load observability\\
Wrist wrench & Net force and torque & Assembly, compliant interaction & Cannot localize arbitrary multiple contacts\\
Multimodal skin & Complementary local signals & Whole-body contact and exploration & Synchronization and integration\\\bottomrule\end{tabularx}\end{table*}
\subsection{A taxonomy grounded in physical transduction}
The engineering literature provides a broad perspective on tactile sensing \citep{dahiya,K05,cho,zhanghardware,zhuResistive,man}. It is useful to classify sensors by what changes mechanically, how that change is transduced, and what quantity can be recovered after calibration. Dense optical pads such as GelSight \citep{gelsight}, biomimetic marker-based TacTip \citep{tactip} and compact DIGIT \citep{digit} show the potential of high-resolution local contact representations. Modularity can simplify replacement and integration \citep{agarwal}. At the same time, mapping a deformation image to a calibrated distributed wrench is an inverse problem that depends on material and geometry, as illustrated by finite-element ground truth approaches \citep{sferrazzaFEM} and reviewed by \citet{fangforce}.

Optical devices are especially powerful when small relative motions, contact geometry and surface texture are essential. Their physical construction can offer compliant contact and environmental-light isolation. Some high-speed or miniaturized implementations reduce the conventional packaging and sampling constraints. Consequently, it is inaccurate to claim that all camera-based sensors are slow, fragile or incapable of force estimation. The appropriate question is whether a particular design meets the task's effective requirements. In fast impact detection, a direct dynamic transducer can be simpler; for pressure mapping on a curved humanoid body, conformable arrays may be more practical; for detailed local shape reconstruction, an optical pad may be more suitable. A comparison should quantify end-to-end loop delay and useful information at the physical interface, not just camera resolution or advertised sampling rate.

Magnetic elastomer sensors such as ReSkin and AnySkin \citep{reskin,anyskin} illustrate replaceable skin designs in which magnetic field readings encode deformation. Their potential advantages include compactness and tolerance of certain packaging constraints; external field disturbances, field-to-deformation coupling, installation variation and calibration remain application-specific issues. Resistive sensing can yield low-cost distributed measurements but the mechanical stack and electronics can introduce drift or hysteresis. Capacitive sensing can provide rich spatial response and thin form factors, but electromagnetic shielding, parasitic capacitance and deformation-dependent coupling need attention. Piezoelectric elements and contact microphones respond well to transient mechanical events; a hybrid with static pressure or displacement sensing may be needed for sustained load. Temperature or heat-flow sensing can provide material-related cues that neither camera-based deformation nor a pure force array measures directly.

\subsection{Measurement quality is a systems property}
Sensor evaluations should specify spatial coverage and sampling pitch, calibrated normal and tangential sensitivity, saturation, cross-axis coupling, repeatability, drift, noise spectra, dynamic range, effective bandwidth, and delay from physical event to actuation. Metrics are coupled. High spatial density can increase communication and processing load; a thick compliant layer can attenuate high-frequency vibration and distribute local forces; a stiff pad can preserve geometry while changing frictional behavior and allowable contact force. The useful bandwidth of a sensing chain is constrained by mechanics, electronics, communication, filtering, inference and actuation. A camera frame rate is not the closed-loop control bandwidth, and a high taxel scan rate is not evidence that a learned policy responds at that rate.

A timing budget can be expressed as $\tau_{\rm loop}=\tau_{\rm sensing}+\tau_{\rm communication}+\tau_{\rm inference}+\tau_{\rm control}+\tau_{\rm actuation}$. The summation is an approximation for sequential processing; pipelined implementations require measurement of actual event-to-response latency and jitter. A delay $\tau$ can produce a phase lag $-\omega\tau$ at angular frequency $\omega$. Thus the same representation may be suitable for a slow reconstruction process and inadequate for a high-bandwidth contact reflex. Latency should be reported together with the task's disturbance timescale, sensor location and control strategy.

\begin{table*}[t]\centering\caption{Task-driven measurement requirements. No technology is universally preferred; these are design considerations, not measured performance rankings.}\small
\begin{tabularx}{\textwidth}{p{28mm}p{37mm}YY}\toprule Task & Required physical evidence & Candidate sensing complement & Critical system constraint\\\midrule
Precision insertion & Relative contact pose, wrench, contact mode & Optical geometry plus wrist wrench or calibrated array & Occluded alignment, jamming and bounded force\\
Fragile grasping & Normal force, tangential load, early slip & Local force and dynamic sensing; optical shear if calibrated & Response delay and pressure limits\\
In-hand rolling & Contact location and relative motion at multiple digits & Distributed directional skin, compact optical pads, proprioception & Curved coverage, coordination, contact transitions\\
Texture exploration & Spatial variation, vibration, sliding parameters & Optical surface detail, vibration and force & Repeatable speed and contact load\\
Unknown compliance & Force--displacement trajectory & Calibrated force and robot displacement, local deformation & Separation of sensor and object compliance\\
Whole-body handling & Distributed contacts, spatial localization, net wrench & Flexible skin arrays and joint or wrist sensing & Coverage, cable routing, power, repairability\\
Industrial assembly & Contact forces, tolerance, repeatability & Rugged local sensing and wrist wrench & Cycle time, wear, contamination, service life\\\bottomrule\end{tabularx}\end{table*}
\begin{figure*}[t]\centering\begin{adjustbox}{max width=\textwidth}\begin{tikzpicture}[font=\small, x=1cm,y=1cm, box/.style={rounded corners=2pt,draw=navy!75,fill=navy!4,align=center,minimum height=12mm,text width=30mm,inner sep=3pt}, arr/.style={-{Stealth[length=2mm]},draw=navy!75,thick,shorten >=1pt,shorten <=1pt}, lab/.style={font=\footnotesize,align=center}, panel/.style={draw=navy!25,rounded corners=3pt,fill=navy!2}]
\begin{scope}[shift={(0,0)}]
\draw[panel] (-2.35,-2.15) rectangle (2.35,2.3);
\node[font=\bfseries] at (0,1.95) {Optical deformation};
\draw[fill=navy!25,draw=navy] (-1.6,.6) rectangle (1.6,1.25);
\draw[fill=teal!22,draw=teal,thick] (-1.6,.6) .. controls (-.7,.6) and (-.55,.18) .. (0,.18) .. controls (.55,.18) and (.7,.6) .. (1.6,.6) -- (1.6,-.12)--(-1.6,-.12)--cycle;
\draw[arr] (0,1.65)--(0,1.28);
\draw[fill=navy!70] (-.45,-1.1) rectangle (.45,-.72);\draw[teal,dashed] (-.4,-.7)--(-1.3,-.13) (.4,-.7)--(1.3,-.13);\node[lab] at (0,-1.35) {Imager};\node[lab,text width=42mm] at (0,-1.83) {Local shape and marker motion};\end{scope}
\begin{scope}[shift={(5.2,0)}]
\draw[panel] (-2.35,-2.15) rectangle (2.35,2.3);
\node[font=\bfseries] at (0,1.95) {Magnetic elastomer};
\draw[fill=navy!25,draw=navy] (-1.6,.6) rectangle (1.6,1.25);
\draw[fill=purple!22,draw=purple,thick] (-1.6,.6) .. controls (-.7,.6) and (-.55,.18) .. (0,.18) .. controls (.55,.18) and (.7,.6) .. (1.6,.6) -- (1.6,-.12)--(-1.6,-.12)--cycle;
\draw[arr] (0,1.65)--(0,1.28);
\foreach \i in {-1,0,1}{\fill[purple] (\i,.3) circle (2pt);\draw[purple!70] (\i,-.16) arc (90:270:.2);}\draw[fill=navy!40] (-1.5,-.65) rectangle (1.5,-.38);\node[lab] at (0,-1.25) {Field transducer};\node[lab,text width=42mm] at (0,-1.83) {Field changes under deformation};\end{scope}
\begin{scope}[shift={(10.4,0)}]
\draw[panel] (-2.35,-2.15) rectangle (2.35,2.3);
\node[font=\bfseries] at (0,1.95) {Pressure array};
\draw[fill=navy!25,draw=navy] (-1.6,.6) rectangle (1.6,1.25);
\draw[fill=gold!22,draw=gold,thick] (-1.6,.6) .. controls (-.7,.6) and (-.55,.18) .. (0,.18) .. controls (.55,.18) and (.7,.6) .. (1.6,.6) -- (1.6,-.12)--(-1.6,-.12)--cycle;
\draw[arr] (0,1.65)--(0,1.28);
\foreach \i in {-1.35,-.9,-.45,0,.45,.9,1.35}{\draw[fill=gold!35,draw=gold] (\i-.18,-.55) rectangle (\i+.18,-.2);}\node[lab] at (0,-1.25) {Taxel electrodes};\node[lab,text width=42mm] at (0,-1.83) {Distributed normal loading};\end{scope}
\end{tikzpicture}\end{adjustbox}\caption{Original engineering comparison of sensing chains. Transduction mechanisms observe different projections of the contact field; the representation must retain both the information and its limitations. The illustrations are schematic, not device-specific hardware drawings.}\end{figure*}
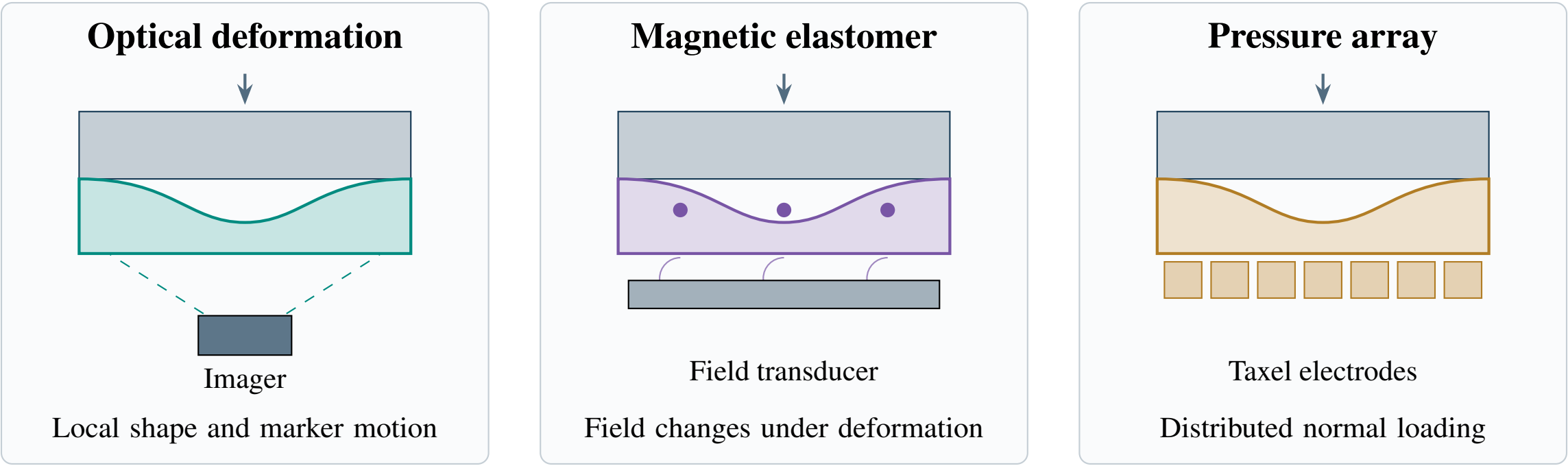

\subsection{Sensor selection as co-design}
An embodiment design can be selected by minimizing expected deployment cost over a distribution of tasks:
\begin{equation}
(m^*,\pi^*)=\arg\min_{m,\pi}\mathbb E[L_{\rm task}+\lambda C(m,\pi)],
\end{equation}
where $m$ includes placement, morphology and transduction, $\pi$ is the policy, and $C$ includes energy, latency, integration, maintenance and data acquisition. This proposed criterion makes explicit that the best sensor depends on the controller and available complementary measurements. It also suggests the use of heterogeneous sensors in one embodiment: localized optical fingertips for precision tasks, low-dimensional directional taxels for distributed support, and wrist wrench for gross interaction. The scientific question is how to combine their observation models without losing the information that makes each useful.

\section{Tactile representations and learning through embodiment}
A representation is useful only relative to the information it preserves and the task it supports. Early studies investigated physically motivated descriptors for multimodal skin, object-property recognition and in-hand surface texture \citep{K01,K02,K04,K12}. These studies illustrate that invariance to exploration conditions was a research question before contemporary foundation models. The tactile data review of \citet{K33} provides an additional perspective on how data structures shape perception. Scalar streams, local images, spatiotemporal arrays, point clouds, contact graphs and latent state distributions each impose different inductive biases.

Reconstruction, contrastive learning, masked modeling and predictive learning are objectives, not mutually exclusive architectures. Reconstruction may retain device-specific appearance. Contrastive objectives depend critically on how positive pairs are defined: aligning two observations of the same object under different loading may remove precisely the information needed for force regulation. A useful objective combines task-relevant prediction with physical supervision when available. For example,
\begin{equation}
\mathcal L=\lambda_r\mathcal L_r+\lambda_p\mathcal L_p+\lambda_f\mathcal L_f,
\end{equation}
where reconstruction, action-conditioned prediction and physical target losses have separately tuned weights. This is a design template, not a demonstrated optimal objective.

Embodiment determines which contacts can be established and how observations relate to commands. Finger curvature, compliance, actuation and reachable workspace are part of the learning problem. A model that transfers between sensors attached to the same gripper has not necessarily transferred between embodiments. Sensor morphology should be recorded with data, and action representations should include coordinate frames and units. For dynamic surface perception, the TacSER and action-conditioned latent filter study \citep{K31} is directly relevant to the distinction between static encoding and interaction-conditioned inference.
\subsection{A representation is a sufficient statistic only relative to a task}
Let $z_t=\phi(y_{1:t},a_{0:t-1},m)$ be a latent representation. A sufficient statistic for predicting contact geometry need not be sufficient for predicting slip or object mass. An ideal task-relevant representation would preserve the conditional distribution of future rewards, constraints or physical targets for every feasible action of interest. For a target variable $v$ and a family of candidate actions $A$, a conceptual criterion is
\begin{equation}
 p(v\mid h_t,A)=p(v\mid z_t,A),
\end{equation}
where $h_t$ is the full sensorimotor history. Equality is rarely verifiable for realistic systems. It nevertheless clarifies why an information bottleneck must be designed relative to task objectives. Static semantic alignment can be sufficient for material categories and insufficient for local contact control. Conversely, an accurate force representation may omit geometry needed to infer pose. The appropriate solution may be a structured state with multiple resolutions rather than a single universal embedding.

Physically motivated representations include spatial pressure moments, marker displacement, frequency-domain vibration descriptors, contact normals, relative transforms and force histories. The early tactile descriptors in \citet{K01,K02,K04,K12} exemplify the importance of explicit signal statistics and exploration parameters. Learned representations can complement these descriptors by capturing nonlinear relationships and nuisance variability. In particular, contact maps in a local coordinate frame are useful for geometry, wrench vectors for force regulation, and temporally aligned features for dynamic events. Continuous fields and point sets provide alternatives to rasterization when sensor geometry is irregular. The work on tactile implicit fields \citep{functasets} and canonical force-based pretraining \citep{wu3d} illustrates this direction.

\subsection{Self-supervision: objectives, physical invariances and failure modes}
Reconstruction uses a latent code to recover observations; masked reconstruction restricts available context and encourages predictive spatial structure \citep{mae,tacmae}. An autoencoder minimizing image error can prioritize texture of the sensing membrane or illumination artifacts rather than contact forces. Quantized codes such as those studied in UniT \citep{unit} can improve compactness and reuse, but discretization can introduce discontinuities near safety thresholds. The transfer evaluation should therefore include continuous physical regressions and contact transitions, not solely reconstruction or classification.

Contrastive learning \citep{cpc} uses the definition of positive and negative pairs to encode invariances. A cross-sensor positive pair should correspond to the same physical interaction, not merely the same object name. If one sensor measures geometry and another measures vibration, the common information is only a subset of either signal. Requiring identical latent vectors may suppress informative modality-specific evidence. A shared latent space together with private residual features can mitigate this. Positive pairs from adjacent time steps can also be wrong across slip onset or contact release; augmentation must preserve the physical variable being learned. Non-contrastive self-distillation \citep{byol,dino} and joint-embedding prediction \citep{jepa} avoid certain negative-pair design requirements but still depend on physically valid targets and views.

The optical tactile pretraining family Sparsh \citep{sparsh} compares masked and self-distilled objectives at scale. Its published proceedings record describes more than 460,000 optical tactile images and a six-task benchmark. T3 \citep{t3} uses a shared transformer trunk with sensor-specific input mappings and task-specific outputs. The published record reports over three million observations across 13 camera-based sensors and 11 tasks. Both are important contributions to optical sensor transfer, but their scope is not a demonstration of transfer across all physical transduction technologies. This distinction should be reflected in any survey that uses the phrase ``general tactile representation.'' The extension to multisensory touch in \citet{sparshx} introduces a different question: how to jointly encode optical, vibration, motion and pressure signals without collapsing their complementary information.

Temporal prediction extends representation learning from appearance toward interaction. T-DEX \citep{tdex} uses exploratory robotic play and self-supervision before learning manipulation behavior. exUMI \citep{exumi} connects task-independent action-aware representations to portable teaching. AnyTouch and its second version \citep{anytouch,anytouch2} emphasize static and dynamic optical observations across devices. A critical evaluation should ask how much of the prediction advantage persists when action parameters, object physical properties, sensor conditions and contact trajectories are held out simultaneously. Simply predicting adjacent frames can exploit temporal redundancy without recovering useful dynamics. An action-shuffling baseline, for instance, tests whether the model actually uses the commanded intervention.

\begin{table*}[t]\centering\caption{Representation objectives and associated physical tests. Representative works are illustrative; most methods can combine multiple objectives.}\small
\begin{tabularx}{\textwidth}{p{30mm}YYp{39mm}}\toprule Objective & Physical information encouraged & Failure mechanism & Representative records\\\midrule
Reconstruction / masking & Spatial structure and signal content & Sensor appearance dominates, missing temporal physics & \citep{tacmae,unit,functasets}\\
Contrastive alignment & Invariance to defined nuisance factors & Positive pairs suppress meaningful force or shear differences & \citep{dave,cttp,unitouch}\\
Self-distillation & Reusable latent features & Augmentations erase mechanical distinctions & \citep{tdex,sparsh}\\
Multitask supervision & Information shared across physical targets & Dominance of common tasks, unequal units and labels & \citep{t3,wu3d}\\
Action-conditioned prediction & Contact evolution and future physical evidence & Predicts correlates of training actions, fails under interventions & \citep{mandil,exumi,K31}\\
Multisensory alignment & Shared and complementary physical cues & Collapses private information or ignores missing modalities & \citep{m3l,sparshx}\\\bottomrule\end{tabularx}\end{table*}
\begin{figure*}[t]\centering\begin{adjustbox}{max width=\textwidth}\begin{tikzpicture}[font=\small, x=1cm,y=1cm, box/.style={rounded corners=2pt,draw=navy!75,fill=navy!4,align=center,minimum height=12mm,text width=30mm,inner sep=3pt}, arr/.style={-{Stealth[length=2mm]},draw=navy!75,thick,shorten >=1pt,shorten <=1pt}, lab/.style={font=\footnotesize,align=center}, panel/.style={draw=navy!25,rounded corners=3pt,fill=navy!2}]
\node[box,draw=teal!75,fill=teal!7,text width=30mm] (o) at (-5.8,1.6) {Optical / geometry};
\node[box,draw=gold!75,fill=gold!7,text width=30mm] (a) at (-5.8,0) {Array / pressure};
\node[box,draw=purple!75,fill=purple!7,text width=30mm] (v) at (-5.8,-1.6) {Force / vibration};
\node[box,draw=navy!75,fill=navy!7,text width=39mm] (z) at (0,0) {Shared physical\\interaction state};
\node[box,draw=teal!75,fill=teal!7,text width=39mm] (p) at (0,-2.05) {Private sensor\\information};
\node[box,draw=navy!75,fill=navy!7,text width=30mm] (e) at (5.8,1.6) {Physical inference};
\node[box,draw=purple!75,fill=purple!7,text width=30mm] (d) at (5.8,0) {Dynamics prediction};
\node[box,draw=gold!75,fill=gold!7,text width=30mm] (c) at (5.8,-1.6) {Control / risk};
\draw[arr] (o.east) -- ++(.45,0) |- (z.west);
\draw[arr] (a.east) -- ++(.45,0) |- (z.west);
\draw[arr] (v.east) -- ++(.45,0) |- (z.west);
\draw[arr] (z.east) -- ++(.45,0) |- (e.west);
\draw[arr] (z.east) -- ++(.45,0) |- (d.west);
\draw[arr] (z.east) -- ++(.45,0) |- (c.west);
\draw[arr] (z.south) -- (p.north);
\end{tikzpicture}\end{adjustbox}\caption{Original representation taxonomy separating device-specific observations, a structured shared contact state, private modality information and downstream decoders. This is a proposed interface, not a reproduced neural architecture.}\end{figure*}
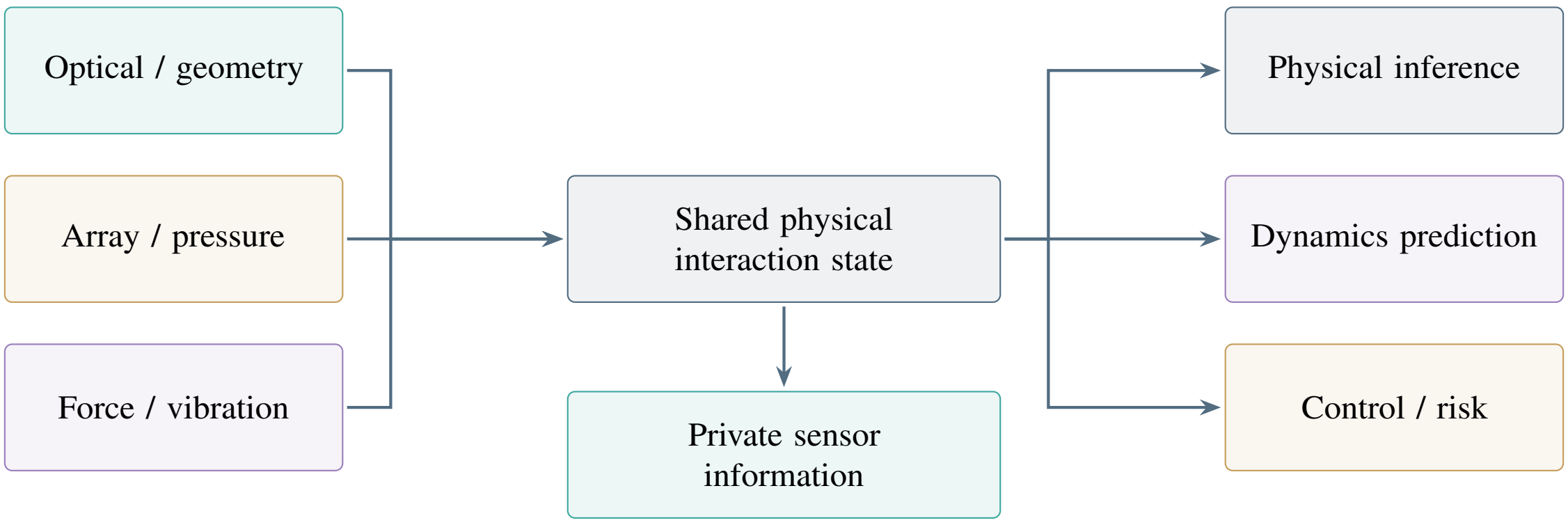

\subsection{Learning through embodiment rather than data association alone}
Physical experience consists of trajectories in a coupled action--observation space. Data collection from a different body changes reachable contact modes, action semantics and sensor mechanics. A human demonstrating a grasp uses different fingertip compliance, degrees of freedom and proprioception from a robot. A model can learn a mapping between those observation spaces, but a correspondence between latent touch signals does not guarantee that the same movement is executable by both bodies. The problem is joint alignment of physical effects and action constraints. A robot may need to reproduce a human's intended contact transition rather than its exact joint trajectory.

Embodiment can be included as an explicit conditioning variable $e$, representing kinematics, geometry, actuator limits, sensor poses and compliance. Morphology-aware representations can express contact position relative to a link and wrench in a common coordinate frame. Joint commands remain body-specific. A reusable physical action vocabulary might contain displacement along a local tangent, load regulation, contact acquisition, or a desired object twist. Its implementation depends on inverse kinematics, force control and feasible contacts. This is more defensible than assuming that a tokenized joint action space can be universally transferred. Learning should exploit the body's physical capabilities, not merely tolerate its differences.

\section{Interactive perception and physical knowledge acquisition}
Interactive perception uses physical actions to reveal otherwise ambiguous properties. Active perception additionally chooses actions to improve information or reduce task-relevant uncertainty. A robot can interact without actively selecting informative actions; the two concepts should not be conflated. The earlier active object-learning studies \citep{K08,K13} and transfer-learning studies \citep{K10,K11} form a historical bridge from exploratory tactile sensing to modern reusable interaction models. The work on information gain criteria \citep{K16} highlights that action selection itself requires evaluation.

For a belief $b_t$ over unknown parameters, an expected information objective is
\begin{equation}
G(a)=\mathbb E_{y\mid b_t,a}[D_{KL}(b_{t+1}\Vert b_t)].
\end{equation}
An information-maximizing action may not be the best task action: probing a fragile object can be harmful and identifying an irrelevant parameter consumes time. A risk-aware objective can combine expected task value, information gain and resource cost, subject to physical constraints. Information value should be conditioned on what the robot needs to know for a particular decision, rather than entropy reduction alone.

Pressing may reveal a local force--displacement relationship but does not uniquely identify material modulus. Sliding can reveal frictional behavior and surface texture but depends on velocity, loading and contact geometry. Lifting can reveal mass when inertial and external forces are accounted for. Multiple orientations can constrain center of mass; the exploration study by \citet{K09} addresses this physical inference problem. Pushing reveals coupled frictional and inertial effects; \citet{K23} connects active interaction with object inference. These are not interchangeable exploratory primitives. Their usefulness depends on sensor placement, feasible actions and the uncertainty to be resolved.
\begin{figure*}[t]\centering\begin{adjustbox}{max width=\textwidth}\begin{tikzpicture}[font=\small,force/.style={-{Stealth[length=2mm]},thick,draw=purple}]
\foreach \x/\lab/\desc in {0/Press/Local compliance,5.3/Slide/Friction and texture,10.6/Lift/Mass and stability}{
\begin{scope}[xshift=\x cm]
\fill[navy!4] (-.15,-.6) rectangle (4.65,3.0);
\node[font=\bfseries] at (2.25,2.7) {\lab};
\ifdim\x pt=10.6pt
\fill[gold!45] (1.55,.65) rectangle (2.95,1.65);
\draw[navy,line width=5pt] (1.3,.75)--(1.3,1.95)--(3.2,1.95)--(3.2,.75);
\fill[teal] (1.35,.8) rectangle (1.55,1.5);\fill[teal] (2.95,.8) rectangle (3.15,1.5);
\draw[force] (2.25,2.0)--(2.25,2.4);
\else
\fill[gold!45] (.55,.55) rectangle (3.95,1.05);
\fill[navy!70] (1.55,1.2) rectangle (2.95,1.85);
\fill[teal] (1.55,1.05) rectangle (2.95,1.2);
\ifdim\x pt=0pt \draw[force] (2.25,2.4)--(2.25,1.9);\else \draw[force] (1.35,2.15)--(3.15,2.15);\fi
\fi
\node[align=center] at (2.25,-.15) {\desc};
\end{scope}}
\end{tikzpicture}\end{adjustbox}\caption{Original engineering schematic showing three exploratory primitives and their conditional physical interpretation. Forces and motions are illustrative; no measured signals or results are claimed.}\end{figure*}
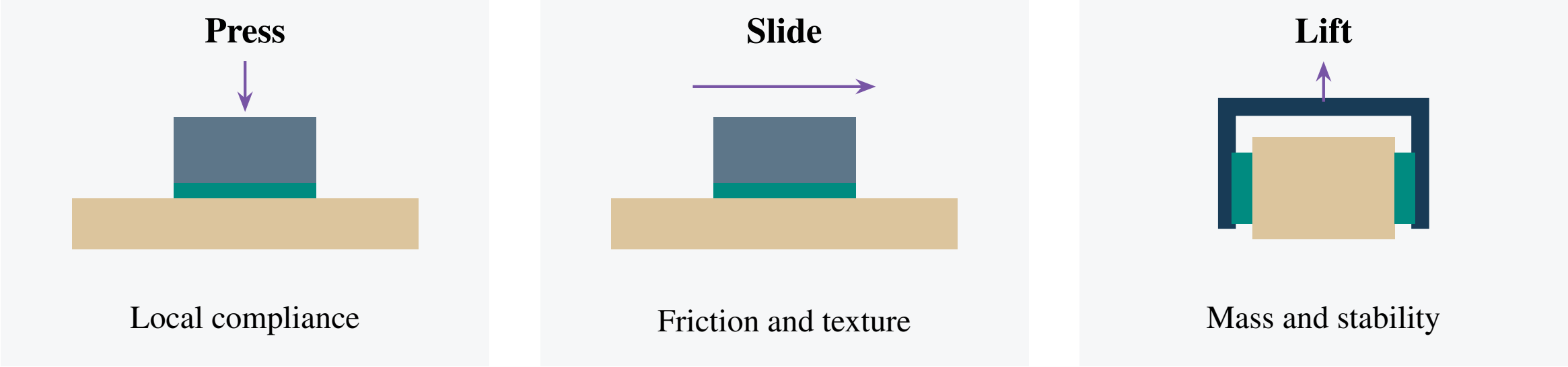
\subsection{Historical continuity: purposeful physical exploration}
The human haptic literature links desired object knowledge to specific exploratory procedures \citep{lederman}. The active perception tradition \citep{bajcsy} and the interactive perception synthesis \citep{bohg} establish the importance of jointly considering actions and observations. Tactile robotics provides a direct realization of these ideas: an exploratory action not only changes the viewpoint but creates a mechanical signal. The direction, force and velocity of the action determine the available evidence. Early active tactile object learning \citep{K08,K13}, adaptive exploratory action selection \citep{K16}, and transfer of prior tactile experiences \citep{K03,K06,K10,K11} make the historical continuity with modern sensorimotor models explicit.

In particular, \citet{K11} presented active prior tactile knowledge transfer (APTKT), in which the robot reuses data and observation-model outputs from previously explored objects. The study considers pressing, sliding and static contact under varied action parameters, using multimodal robotic skin. The publisher abstract reports improvements in discrimination accuracy of around 10\% with one new training sample when adding prior object features, and over 20\% when prior model predictions are also incorporated. These are author-reported results for the paper's discrimination protocol, not comparable to manipulation success rates or evidence of foundation-scale transfer. The methodological relevance is that transferable knowledge includes \emph{how} to explore and interpret the observations, not only a static object embedding. This offers an important precedent for experience-conditioned world models, though the early method is not itself a modern large-scale world model.

A useful taxonomy of exploratory decisions separates target selection (which object or region), modality selection (look, touch, wrench or multimodal), primitive selection (press, slide, push, lift, roll), parameter selection (force, velocity, duration, path), and termination (whether additional observations justify their cost). An agent might use visual context to propose a contact region, tactile signals to infer compliance, and subsequent proprioception to register contact in the global frame. All stages may be adapted according to the evolving belief. In contrast, a fixed sequence of contacts can be informative but does not demonstrate adaptive exploration.

\subsection{Decision-theoretic action selection}
Information gain about a parameter $\theta$ is conditional on the anticipated distribution of measurements. In manipulation, some uncertainty is more important than others. For grasping a sealed container, knowing that mass exceeds the gripper's capacity matters more than exact surface texture. The expected value of sample information (EVSI) provides a decision-centered criterion:
\begin{align}
V(b)&=\max_{u\in\mathcal U}\mathbb E_{s\sim b}[R(s,u)],\\
\mathrm{EVSI}(a)&=\mathbb E_{y\mid b,a}[V(b^{a,y})]-V(b).
\end{align}
This expression is appropriate for a simplified non-destructive probing decision with a fixed downstream state distribution; in general, exploratory actions also change the object state and task value. A belief-space policy must then include state transition, observation, costs and horizon. A practical one-step objective can combine expected task progress, information gain, time and risk, but its coefficients are application-specific and should be validated. An information-seeking action can be penalized if it risks damaging an object, exceeding force limits or creating an unrecoverable contact configuration.

Uncertainty in a physical model should be reduced selectively. If multiple candidate models produce the same feasible control decisions, further identification may not improve performance. Conversely, uncertainty near a stability boundary can justify an additional probe. This principle helps reconcile task-driven manipulation and active perception: both can be framed as choices over future beliefs and physical states. Exploratory and exploitation actions are not always distinct; a gentle push to reposition an object can also provide evidence about friction. Planning for dual effects is harder than optimizing an independent reconstruction metric, but is closer to physical autonomy.

\subsection{Physical-property inference and experiment design}
\begin{table*}[t]\centering\caption{Action--property--observation relationships. The examples describe conditional observability, not unique recovery of intrinsic properties.}\small
\begin{tabularx}{\textwidth}{p{24mm}p{29mm}YY}\toprule Property & Informative interaction & Measurements and assumptions & Confounding factors\\\midrule
Local geometry & Light contacts, rolling, contour following & Contact position and orientation registered to robot frame & Deformation, occlusion, calibration and moving object\\
Texture & Controlled sliding & Vibration or deformation pattern with known speed and load & Friction, pad mechanics, anisotropy, wear\\
Effective stiffness & Press and unload & Calibrated force--displacement trajectory & Sensor compliance, contact area, viscoelasticity\\
Friction & Controlled shear or sliding & Normal and tangential loads, contact mode & Velocity, pressure, contamination, stick--slip\\
Mass & Quasi-static lift & Gravity-aligned net force with known external contacts & Acceleration, gripper bias, support forces\\
Center of mass & Multiple load orientations & Wrench and pose; stable grasp and known gravity & Changing grasp, liquid slosh, unknown contact forces\\
Inertia & Bounded dynamic excitation & Applied torque, angular acceleration and geometry & Friction, actuator dynamics and coupled contacts\\
Articulation & Push, pull and constrained motion & Relative link motion, wrench and contact tracking & Joint limits, friction, contact slip and wrong topology\\
Thermal response & Sustained contact & Temperature or heat flux with boundary conditions & Initial temperature, contact area and sensor heat capacity\\\bottomrule\end{tabularx}\end{table*}

Consider the difference between estimating friction and avoiding slip. Slip prevention can succeed without an explicit coefficient if the controller uses reliable slip indicators and applies sufficiently gentle correction. However, a friction estimate becomes valuable when planning candidate actions or deciding whether a grasp can support a particular load. Under an ideal point-contact model, the ratio $\|f_t\|/f_n$ gives a lower bound on the static coefficient for a sticking observation. At impending sliding under appropriate assumptions it can inform an estimate. Without exciting the tangential direction, repeated normal-force data may reveal little about friction. The same issue arises for mass and inertia: passive observation of a stationary object does not identify its inertial response. Purposeful excitation is an experimental intervention with an associated risk budget.

In geometry estimation, tactile measurements are precise locally but sparse globally. Visuo-tactile point cloud registration \citep{K15,K19} addresses the alignment of local contacts and scene observations. Graph registration \citep{K21,K22} can improve the robustness of correspondence estimation, although the registration algorithm alone is not evidence of physical property inference. The transparent-object study \citep{K24} motivates tactile measurements when optical scene reconstruction is ambiguous. ViTract \citep{K25} uses probabilistic superquadric estimation and modality-specific information gain to choose between visual and tactile exploration. Its model-based shape abstraction provides a useful contrast with general latent encoders: it has a specific physical interpretation and exploration criterion, but the representation is constrained by the expressive power of the chosen shape primitives. The paper's published abstract reports improved real-robot shape estimation against its baselines; the full trial-level results require extraction before cross-study numerical comparison.

\subsection{Active perception in foundation-model systems}
The modern challenge is to scale these principles across more varied objects, action spaces and tasks. A foundation representation can serve as a prior for exploration, but it does not specify which physical experiment resolves a particular uncertainty. An interaction-aware system could use the prior to propose object hypotheses, estimate expected observations under candidate probes, rank actions by task value, and update the belief after executing a safe action. The prior can also be wrong: a semantic model may infer that a familiar-looking cup is rigid when it is actually collapsible. Physical experimentation should be able to override high-level semantic predictions. Conversely, a local contact may not identify global object structure; visual context and prior knowledge remain useful. The combination is a probabilistic evidence integration problem, not simply fusion of tokens.

\section{Multimodal inference and predictive perception}
Vision supplies global scene geometry and semantic priors; touch supplies local contact evidence; proprioception locates the sensing interface in the robot frame. A multimodal belief can be updated by likelihoods that account for sensor reliability and dependence. Multiplying likelihoods without accounting for shared noise or prior information can produce overconfident estimates. Cross-modal alignment, fusion and transfer should be distinguished: alignment establishes correspondence, fusion combines evidence, and transfer uses knowledge from one modality or domain to improve another.

Deep active cross-modal transfer \citep{K20} connects learning and exploratory selection. Active point cloud registration and dense-clutter perception \citep{K15,K19} exemplify the geometric relationship between tactile contacts and scene estimates. Robust registration techniques \citep{K21,K22} are enabling methods, not by themselves demonstrations of tactile manipulation. Transparent object reconstruction \citep{K24}, ViTract \citep{K25}, and shared visuo-tactile interactive perception \citep{K29} illustrate complementary motivations for physically acquiring local evidence when visual observations are insufficient.

Predictive perception extends inference by estimating possible future observations and physical states before an action is executed. The predictive cross-modal exploration work \citep{K27,K30} explicitly links predictive inference to action selection. The 2026 cross-modal object perception manuscript \citep{K35} is included as a publicly available preprint, not as evidence of journal acceptance. A central challenge for predictive systems is the distinction between predicting the tactile image and predicting the causal variables relevant to a task. A visually plausible future contact need not correctly predict wrench, slip or damage.
\subsection{Multimodal correspondence and uncertainty}
Several families of methods illustrate distinct multimodal objectives. Vision--touch representation learning for contact-rich tasks \citep{lee} and masked multimodal learning \citep{m3l} exploit complementary measurements without requiring full physical annotation. The MViTac study \citep{dave} uses contrastive learning, while 3D-ViTac \citep{vitac3d} relates visual and tactile observations in a spatially grounded representation for manipulation. ViTacFormer \citep{vitacformer} and predictive force attention \citep{adaptivefusion} represent attention-based and adaptive approaches. An attention weight, however, should not be equated with calibrated uncertainty or causal contribution. Its numerical value is dependent on network parameterization and may not reflect whether a modality supplies uniquely necessary information.

Spatial registration is essential when contact observations are localized. A tactile patch provides information in its own coordinate frame; robot kinematics locate the patch relative to the object or environment. Coordinate and timestamp errors can be comparable to the geometric tolerances of insertion. A multimodal model should account for transform uncertainty and latency. Measurements should not be combined as though they are synchronized when one describes a pre-contact configuration and the other a post-contact state. Learned fusion may compensate for some regular errors in the training domain but can fail after calibration changes or an unexpected contact transition.

Cross-modal semantic alignment is a different objective from joint physical state estimation. Human-collected vision and touch in Touch and Go \citep{touchgo}, the touch--vision--language dataset of \citet{tvl}, and Binding Touch to Everything \citep{unitouch} expand the scope of multimodal representation. Tactile-language models such as Octopi \citep{octopi,octopi15} introduce language-level property descriptions and reasoning. Tac-DINO \citep{tacdino} motivates alignment at local visual patches rather than whole images, and FG-CLTP \citep{fgcltp} is an example of fine-grained tactile-language grounding. These approaches are valuable for semantic retrieval and abstraction, but a language label such as ``soft'' need not specify a quantitative force limit or a force--displacement relationship. A model used for manipulation must connect semantic descriptions to action-conditioned physical constraints.

\subsection{Predictive perception and physically meaningful targets}
Prediction can occur at multiple levels: a future tactile frame, a contact event, an object state, a parameter posterior, or a task outcome. These targets encode different information. An image predictor may be sufficient for surface tracking when image differences reliably indicate relative motion, but less suitable for force-sensitive interaction if image brightness can change independently of loading. A contact-event predictor can support rapid feedback but may omit continuous geometric information. A physical state predictor is interpretable but requires labels, a structured inference model or an appropriate inductive bias. In practice, multiple targets can be combined.

A proposed action-conditioned objective is
\begin{align}
\mathcal L_{\rm pred}={}&\lambda_y[-\log p_\psi(y_{t+1:t+H}\mid z_t,A)]\\
&+\lambda_c\mathcal L_{\rm contact}+\lambda_s\mathcal L_{\rm state}\\
&+\lambda_u\mathcal L_{\rm uncertainty}+\lambda_p\mathcal L_{\rm physics}.
\end{align}
The terms represent probabilistic sensor forecasting, contact-event prediction, physical-state estimation, uncertainty calibration, and soft physical consistency. They are illustrative; the weights and targets must be chosen for the task, and physical labels may be unavailable. A hard constraint for safety should not be replaced solely by a penalty in training. In particular, predictions used for selecting high-force actions require uncertainty-aware checking at execution time.

Predictive tactile learning has task-specific precedents. Action-conditioned slip prediction \citep{mandil}, proactive trajectory adaptation \citep{nazSlip,nazSlip25}, and the TacSER action-conditioned latent filter \citep{K31} demonstrate connections between future interaction and perception. The predictive visuo-tactile work of \citet{K30} explicitly addresses latent object properties including mass, center of mass, friction, stiffness and shape. Its institutional publication record reports real-robot experiments on planar objects and applications in tracking, goal-driven tasks and environmental change detection. This is a concrete bridge between interactive physical inference and contemporary world models: the estimated properties support predictions of physical consequences. It does not by itself establish generalization across unrestricted contact geometries or robot bodies.

The 2026 preprint Cross-Modal Visuo-Tactile Object Perception \citep{K35} proposes a Cross-Modal Latent Filter (CMLF) for time-evolving physical beliefs and bidirectional transfer of visual and tactile priors. The authors report improved estimation under uncertainty and cross-modal coupling phenomena. Its public arXiv abstract establishes the preprint and methodological claims, not acceptance at Nature Machine Intelligence. This research direction suggests that future foundation models should treat modalities as sources of evolving, uncertain physical beliefs rather than only inputs to a joint embedding. A core question is whether priors remain calibrated under misleading visual appearance or misleading local tactile evidence. An effective filter must recover from both types of conflict.

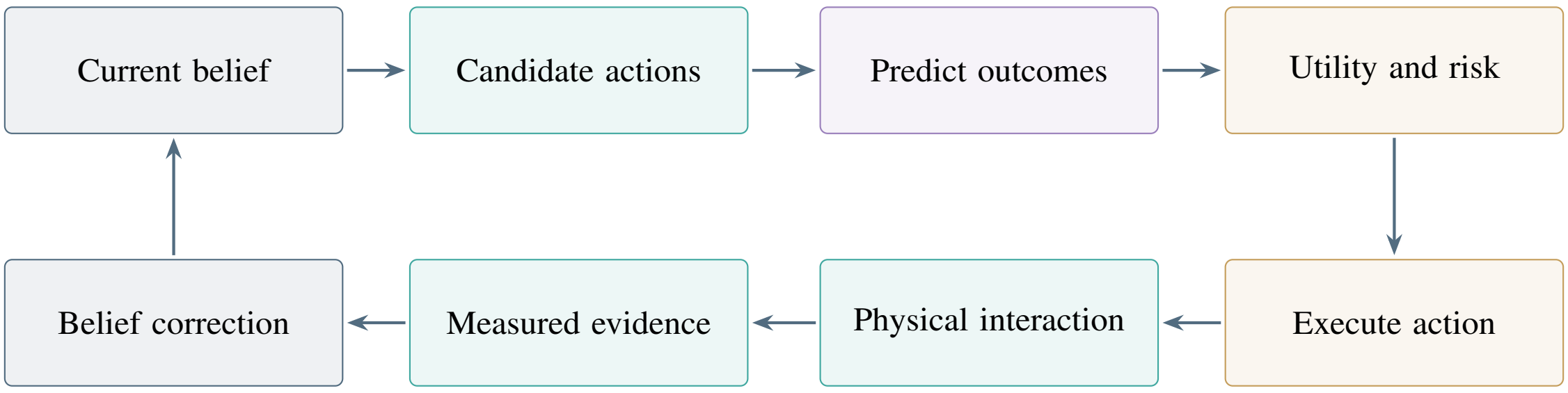
\begin{figure*}[t]\centering\begin{adjustbox}{max width=\textwidth}\begin{tikzpicture}[font=\small, x=1cm,y=1cm, box/.style={rounded corners=2pt,draw=navy!75,fill=navy!4,align=center,minimum height=12mm,text width=30mm,inner sep=3pt}, arr/.style={-{Stealth[length=2mm]},draw=navy!75,thick,shorten >=1pt,shorten <=1pt}, lab/.style={font=\footnotesize,align=center}, panel/.style={draw=navy!25,rounded corners=3pt,fill=navy!2}]
\node[box,draw=navy!75,fill=navy!7,text width=30mm] (b) at (-5.8,1.2) {Current belief};
\node[box,draw=teal!75,fill=teal!7,text width=30mm] (a) at (-1.95,1.2) {Candidate actions};
\node[box,draw=purple!75,fill=purple!7,text width=30mm] (p) at (1.95,1.2) {Predict outcomes};
\node[box,draw=gold!75,fill=gold!7,text width=30mm] (v) at (5.8,1.2) {Utility and risk};
\node[box,draw=gold!75,fill=gold!7,text width=30mm] (u) at (5.8,-1.2) {Execute action};
\node[box,draw=teal!75,fill=teal!7,text width=30mm] (m) at (1.95,-1.2) {Physical interaction};
\node[box,draw=teal!75,fill=teal!7,text width=30mm] (o) at (-1.95,-1.2) {Measured evidence};
\node[box,draw=navy!75,fill=navy!7,text width=30mm] (f) at (-5.8,-1.2) {Belief correction};
\draw[arr] (b.east) -- (a.west);
\draw[arr] (a.east) -- (p.west);
\draw[arr] (p.east) -- (v.west);
\draw[arr] (v.south) -- (u.north);
\draw[arr] (u.west) -- (m.east);
\draw[arr] (m.west) -- (o.east);
\draw[arr] (o.west) -- (f.east);
\draw[arr] (f.north) -- (b.south);
\end{tikzpicture}\end{adjustbox}\caption{Original belief-space predictive perception loop. Candidate actions are evaluated using predicted physical states and observations; executed actions produce new evidence and update the state estimate. The feedback path denotes model adaptation, not guaranteed convergence.}\end{figure*}
\subsection{Evaluating predictive perception beyond forecast error}
Prediction accuracy must be interpreted relative to the decision. A small average force error can conceal large errors near a breakage threshold; high image similarity can conceal a missed slip onset. Report multi-step physical errors, event precision and recall, onset-time error, calibration, and performance under held-out actions. Compare against an action-blind predictor, persistence, analytic dynamics where applicable, and a matched history encoder. Downstream evaluation should compare manipulation with and without predictive planning, holding the controller and observation budget fixed. Counterfactual claims should be supported by repeated interventions from comparable initial states, not solely reconstruction of trajectories collected under a single behavior policy.

\section{Knowledge transfer and continual adaptation}
Knowledge transfer is not restricted to large pretrained models. Early work on dexterous hands reusing past tactile experience \citep{K03,K06} and active tactile transfer \citep{K10,K11} investigated the reuse of previously acquired information. A modern interpretation separates transferable physical properties, transferable sensor representations and transferable action strategies. An invariant representation is beneficial only when discarded variables are genuinely irrelevant to the downstream decision.

Continual adaptation must distinguish sensor drift from changes in the object. If a robot updates its material model after a sensor is replaced, it may learn the wrong explanation for an observation shift. A model with explicit calibration parameters and uncertainty can help separate these causes. Online updates require safeguards against catastrophic forgetting and unsafe exploratory actions. Transfer should be reported with the number of target observations, adaptation steps, calibration procedures and required task demonstrations.
\subsection{Transfer is a relationship between domains, not a model label}
The historical tactile transfer studies \citep{K03,K06,K10,K11,K20} establish several forms of knowledge reuse. Contemporary pretraining can be regarded as a more scalable instance of this general problem, but transfer mechanisms differ. Instance transfer uses prior observations or models of related objects; representation transfer learns an encoder that can be reused; model transfer adapts predictive dynamics; policy transfer reuses action selection; and embodiment transfer requires mapping between distinct bodies. A claim of generalization should identify the source domain, target domain, held-out factors and amount of target supervision.

Cross-sensor approaches include calibration-conditioned representations \citep{sitr}, contrastive touch-to-touch pretraining \citep{cttp}, multi-device training \citep{t3,anytouch}, force-grounded mappings \citep{uniforce,genforce} and shared representations across diverse sensors \citep{tactx}. Each method confronts a different correspondence problem. An optical-to-optical mapping may align images of the same deformation under different illumination. Optical-to-magnetic transfer requires a common representation of physical deformation or load. Optical-to-vibration transfer cannot generally reconstruct a missing static geometry from a signal that only captures dynamic events. Such information limits are not resolved by stronger domain adaptation alone. The shared representation must support missing-information awareness and task-specific private features.

\subsection{Continual adaptation and memory of physical experience}
A robot used over weeks experiences changes in sensor response, friction, tools, objects and calibration. Continual learning must avoid confounding these changes. One proposed model separates slowly changing sensor parameters $\eta_t$, object parameters $\theta_t$ and rapidly changing contact state $c_t$. Each evolves at a different timescale. Changes in $\eta$ can be diagnosed using calibration objects and known excitation, while changes in $\theta$ can be inferred from task interaction. A model that updates all parameters indiscriminately may compensate for sensor drift by learning erroneous object physics.

Experience memory can be organized around a tuple of object hypothesis, action parameters, sensor configuration, observed contact response, outcome and confidence. Retrieval based on semantic similarity alone can introduce negative transfer: two visually similar containers may differ greatly in mass or compliance. Retrieval based on physical and action-conditioned similarity may be more useful for choosing exploratory actions. Memory should also include failure trajectories and contraindications. The question is not only whether an agent can learn quickly from new experience, but whether it can retain previously acquired skills without degrading safety. Evaluation should measure adaptation speed, retained performance on earlier domains, uncertainty under distribution shift and recovery after hardware replacement.

\begin{figure*}[t]\centering\begin{adjustbox}{max width=\textwidth}\begin{tikzpicture}[font=\small, x=1cm,y=1cm, box/.style={rounded corners=2pt,draw=navy!75,fill=navy!4,align=center,minimum height=12mm,text width=30mm,inner sep=3pt}, arr/.style={-{Stealth[length=2mm]},draw=navy!75,thick,shorten >=1pt,shorten <=1pt}, lab/.style={font=\footnotesize,align=center}, panel/.style={draw=navy!25,rounded corners=3pt,fill=navy!2}]
\node[box,draw=navy!75,fill=navy!7,text width=30mm] (n0) at (-5.925000000000001,0) {Prior objects and\\exploratory actions};
\node[box,draw=teal!75,fill=teal!7,text width=30mm] (n1) at (-1.975,0) {Prior descriptors\\and learned models};
\node[box,draw=gold!75,fill=gold!7,text width=30mm] (n2) at (1.975,0) {New object: few\\exploratory samples};
\node[box,draw=purple!75,fill=purple!7,text width=30mm] (n3) at (5.925000000000001,0) {Transfer and update\\physical knowledge};
\draw[arr] (n0.east) -- (n1.west);
\draw[arr] (n1.east) -- (n2.west);
\draw[arr] (n2.east) -- (n3.west);
\node[lab,text width=145mm] at (0,-1.15) {Conceptual reconstruction of the transfer principle; no source figure or experimental values reproduced.};
\end{tikzpicture}\end{adjustbox}\caption{New conceptual schematic of prior tactile knowledge transfer based on the method reported by \citet{K11}. The diagram is an original review illustration, not a reproduction of their published figure.}\end{figure*}

\section{Grasping and dexterous manipulation}
At a point contact under an ideal Coulomb friction model, admissible tangential force satisfies $\|f_t\|\leq \mu f_n$. This is a constraint on sticking, not a general law for compliant distributed contacts. The grasp map relates contact wrenches to the object wrench; force closure is a geometric/mechanical property under specified assumptions, not a guarantee of robust execution under unknown friction or actuator limits. Tactile feedback enables detection of contact changes and adaptation of grip forces when assumptions fail.

Dexterity requires intentional transitions between sticking, sliding, rolling, pivoting and contact release. Slip may indicate failure during transport but be necessary during in-hand repositioning. Therefore a binary slip classifier must be interpreted relative to task intent. High-frequency tactile feedback may be more useful for stabilizing contact than dense semantic inference. A hierarchical architecture can assign slow task decisions to a learned planner and rapid corrections to local feedback. The controller must enforce actuator and contact constraints independently of whether a generative policy predicts a plausible action sequence.
\subsection{Grasp stability as a sequential physical inference problem}
A grasp is a set of contacts and admissible wrenches, not merely a geometric pose. In classical rigid-body manipulation, a grasp map $G$ relates stacked contact forces $f$ to object wrench $w=Gf$ \citep{murray}. Static equilibrium requires $Gf+w_{\rm ext}=0$ under the assumed model. Feasibility also depends on friction cones, normal-force limits, joint torques and object tolerance. Geometrically feasible grasps can fail under uncertain friction, mass distribution, local compliance or contact position. Touch provides evidence about those conditions after contact has been established.

Learning grasp success from vision and touch was studied in the optical tactile grasping experiments of \citet{calandra17}. The primary proceedings abstract reports more than 9,000 grasp trials and an improvement from including tactile measurements in grasp outcome prediction. This study is significant because it directly compares modalities, rather than merely showing a tactile-equipped robot. The follow-up action-conditional regrasping study \citep{calandra18} reports roughly 6,450 trials and evaluates candidate grasp corrections. Together they illustrate a progression from estimating an outcome to predicting the consequence of a proposed adjustment. The experimental domains are still particular gripper and sensor configurations; they should not be generalized to all dexterous hands or all tactile technologies.

Grasping without vision \citep{muraliBlind}, learning reactive grasp control \citep{letac}, and embedded high-resolution touch for grasping \citep{highresHands} represent complementary regimes. Vision-free contact inference is valuable in occlusion, but full absence of vision can also remove global context for grasp planning. A system can rely on visual localization before contact and tactile feedback thereafter. The point at which the policy changes modality weighting should depend on contact state and uncertainty rather than a fixed assumption that one modality is always more reliable.

\subsection{Slip detection, prediction and intervention}
A controller needs to distinguish gross object motion, local partial slip, intended rolling, and vibration unrelated to loss of grasp. Slip detection is a classification or estimation problem; slip prediction forecasts an event under an anticipated action; slip regulation selects a response. These tasks have different evaluation targets. A detector may be accurate but too late for recovery. A predictive model may identify risk but yield no feasible correction because actuator limits have been reached. A stabilizing controller may succeed with coarse binary touch if the relevant feedback is fast. Therefore, the incremental benefit of high-resolution optical sensing must be evaluated relative to directional force and dynamic alternatives at matched latency.

A simple two-finger pinch illustrates the relationship between loading and control. For equal normal forces $f_n$ at both fingers and an object of mass $m_o$ in a vertical quasi-static hold, the idealized condition is $2\mu f_n\geq m_o g$. If friction or mass is uncertain, selecting the largest plausible grip force may violate object damage limits. A risk-aware strategy estimates a safe range of feasible force and adapts it during lifting. This example excludes torsion, acceleration, irregular contact and unequal loading, but illustrates why physical properties, sensing uncertainty and action constraints must be considered jointly. Predictive slip control \citep{nazSlip,nazSlip25} provides a task-specific precedent for using anticipated contact dynamics rather than reacting only after loss of stability.

\subsection{Dexterous manipulation and hybrid contact modes}
In-hand manipulation requires coordinated changes in multiple contact modes. Rolling and sliding can move an object while maintaining support, pivoting can exploit an environmental contact, and finger gaiting can change grasp geometry. Let $c_t$ denote a discrete mode and $x_t$ the continuous configuration; a hybrid model has dynamics $x_{t+1}=F_{c_t}(x_t,a_t,\theta)$ with a mode transition distribution. Near mode boundaries, small changes in force or friction can yield different outcomes. A deterministic average prediction may correspond to no valid physical trajectory. Probabilistic world models should represent alternative modes, and planning should evaluate whether the desired transition is feasible under uncertainty.

Tactile skin supporting normal and shear observations has been studied for in-hand translation \citep{inhand}. T-DEX \citep{tdex} uses robotic play and pretrained representations for dexterous skills, while Text2Touch \citep{text2touch} illustrates language-assisted reward design for tactile manipulation. DexterityGen \citep{dexgen} offers a reusable dexterous motion prior; its cited description is not evidence of a tactile-conditioned policy, and it should be treated as adjacent work on foundation controllers. The distinction is important in reviews that discuss Physical AI broadly: foundation-scale motion generation is relevant to tactile dexterity, but does not demonstrate contact inference unless touch is actually evaluated.

\begin{figure*}[t]\centering\begin{adjustbox}{max width=\textwidth}\begin{tikzpicture}[font=\small, x=1cm,y=1cm, box/.style={rounded corners=2pt,draw=navy!75,fill=navy!4,align=center,minimum height=12mm,text width=30mm,inner sep=3pt}, arr/.style={-{Stealth[length=2mm]},draw=navy!75,thick,shorten >=1pt,shorten <=1pt}, lab/.style={font=\footnotesize,align=center}, panel/.style={draw=navy!25,rounded corners=3pt,fill=navy!2}]
\begin{scope}[shift={(0.0,0)}]
\draw[panel] (-1.75,-1.65) rectangle (1.75,2.05);
\node[font=\bfseries] at (0,1.7) {Stick};
\draw[fill=navy!14,draw=navy] (-1.3,-.45) rectangle (1.3,-.12);
\draw[fill=gold!24,draw=gold,thick] (-.65,-0.10999999999999999) rectangle (.65,0.63);\draw[arr] (0,1.45)--(0,.68);\fill[teal] (0,-.12) circle (2pt);\node[lab,text width=30mm] at (0,-1.15) {Maintain local contact};\end{scope}
\begin{scope}[shift={(3.85,0)}]
\draw[panel] (-1.75,-1.65) rectangle (1.75,2.05);
\node[font=\bfseries] at (0,1.7) {Slide};
\draw[fill=navy!14,draw=navy] (-1.3,-.45) rectangle (1.3,-.12);
\draw[fill=gold!24,draw=gold,thick] (-.65,-0.10999999999999999) rectangle (.65,0.63);\draw[arr] (-.75,1.05)--(.75,1.05);\fill[teal] (0,-.12) circle (2pt);\node[lab,text width=30mm] at (0,-1.15) {Tangential displacement};\end{scope}
\begin{scope}[shift={(7.7,0)}]
\draw[panel] (-1.75,-1.65) rectangle (1.75,2.05);
\node[font=\bfseries] at (0,1.7) {Roll};
\draw[fill=navy!14,draw=navy] (-1.3,-.45) rectangle (1.3,-.12);
\draw[fill=gold!24,draw=gold,thick] (0,.54) circle (.65);\draw[arr,draw=teal] (.8,.65) arc (10:115:.8);\fill[teal] (0,-.1) circle (2pt);\node[lab,text width=30mm] at (0,-1.15) {Changing contact location};\end{scope}
\begin{scope}[shift={(11.55,0)}]
\draw[panel] (-1.75,-1.65) rectangle (1.75,2.05);
\node[font=\bfseries] at (0,1.7) {Release};
\draw[fill=navy!14,draw=navy] (-1.3,-.45) rectangle (1.3,-.12);
\draw[fill=gold!24,draw=gold,thick] (-.65,0.48) rectangle (.65,1.22);\draw[arr] (0,1.26)--(0,1.51);\node[lab,text width=30mm] at (0,-1.15) {Deliberate separation};\end{scope}
\end{tikzpicture}\end{adjustbox}\caption{Original contact-mode illustration for dexterous manipulation. Sticking, sliding, rolling and release are distinct physical modes, and the same sensory event may be desirable or undesirable depending on task intent. No trajectories are measured data.}\end{figure*}
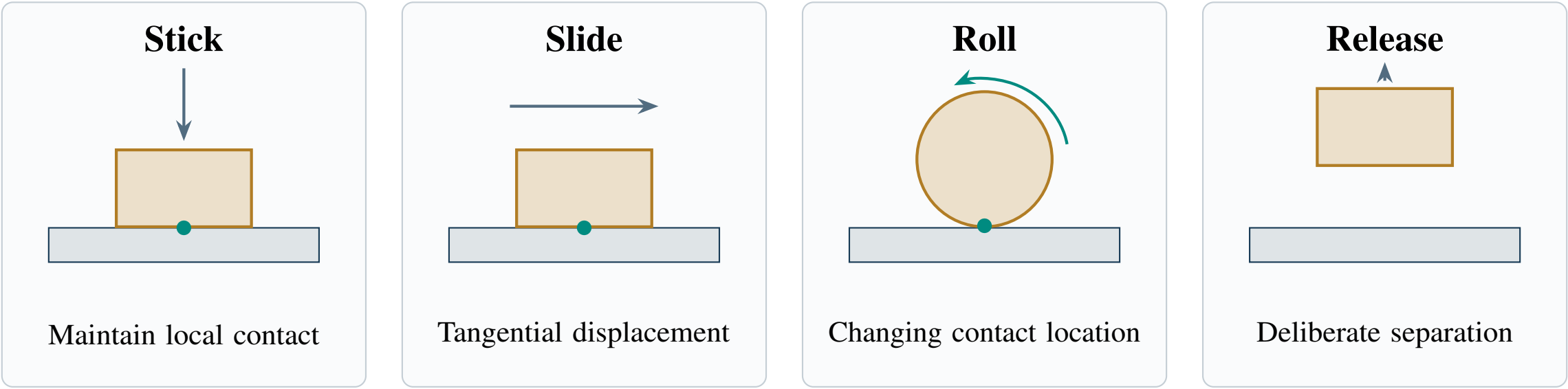
\begin{table*}[t]\centering\caption{Manipulation skill classes, feedback needs and suggested diagnostic outcomes.}\small
\begin{tabularx}{\textwidth}{p{29mm}YYY}\toprule Skill & Information needed & Common failure & Evaluation beyond success\\\midrule
Acquisition and lift & Contact presence, location, load & Missed contact, drop, crush & Force margin, damage, success under novel mass\\
Stabilization & Slip and disturbances & Late detection, excessive grip & Detection lead time, peak force, recovery\\
In-hand repositioning & Relative pose, local shear, contact mode & Unintended slip or contact loss & Pose accuracy, mode transitions, contact efficiency\\
Finger gaiting & Multi-contact support and feasible reach & Loss of force closure & Number of regrasp steps and recovery\\
Tool-mediated manipulation & Gripper--tool and tool--environment contacts & Tool motion in grasp, jamming & Tool-pose error and transmitted wrench\\
Assembly & Alignment and bounded force & Jamming, false success, deformation & Tolerance, cycle time, force excursions\\\bottomrule\end{tabularx}\end{table*}

\section{Manipulating complex objects and environments}
Deformable objects introduce spatially distributed state and changing contact geometry. The work on dynamic center of mass \citep{K07} motivates adaptation when load distribution changes. For cloth, a local contact can constrain edge state while leaving global shape uncertain; visual context and tactile feedback are complementary. For articulated objects, the hidden state includes joint type, axis, configuration, friction and limits. Goal-driven articulated manipulation \citep{K26} and ArtReg \citep{K36} address the coupling of object tracking and manipulation. The supplied 2026 journal metadata for ArtReg requires final verification.

Nonprehensile interaction exploits the environment as part of the manipulation mechanism. A push may simultaneously displace an object and reveal its motion response. Identifiability can remain weak when friction and mass have similar effects under the available actions. Tool use adds another layer of contact between gripper, tool and environment. Industrial insertion requires small alignment errors, bounded force and robust recovery from jamming. A model trained on successful demonstrations alone may fail precisely when tactile information is most informative: during unexpected contact or failure.
\subsection{Rigid objects under uncertain contacts}
Nonprehensile manipulation often deliberately uses environmental constraints, so a gripper-only view is incomplete. Tactile extrinsic dexterity \citep{texterity}, tactile tool manipulation \citep{shirai}, manipulation through deformable membranes \citep{oller23} and tactile-driven extrinsic contact-mode control \citep{oller24} illustrate distinct ways of modeling and exploiting contact. A push can cause translation, rotation, sticking to the pusher or contact loss. Predicting which mode occurs depends on geometry, support friction and pressure distribution. The robot may exploit external surfaces to stabilize or reposition an object rather than attempting to infer every physical parameter before acting. A world model should include relevant environmental contacts rather than only the object held in the hand.

Precision insertion is a particularly informative benchmark because small spatial errors and contact transitions produce measurable consequences. Visuotactile insertion with compliant hands \citep{azulay}, multimodal learning with SAC for peg-in-hole \citep{tang}, and force-domain diffusion \citep{tacdiff} demonstrate different ways to handle uncertainty in contact. The most meaningful comparisons control tolerance, initial pose uncertainty, part geometry, force thresholds, training data and mechanical compliance. A passive compliant end effector can itself absorb alignment errors; a tactile model evaluated on a different gripper may appear superior simply because of its mechanics. An ablation that removes tactile inputs while retaining the same mechanical interface is particularly important for isolating informational value.

\subsection{Deformable and dynamically changing objects}
Cloth, paper, food, cables and soft containers have distributed state. A local tactile observation can reveal contact and local strain while leaving global configuration uncertain. Predictive representations must avoid assuming that a single rigid pose completely describes the object. Vision can provide global shape, while touch indicates whether a gripper has captured an edge, how load is transmitted, or whether the material is slipping. The garment unfolding study \citep{garment}, thin-object manipulation workshop report \citep{pptac}, and ViTac-Tracing preprint \citep{tracing} demonstrate different uses of contact information. The earlier dynamic center-of-mass manipulation study \citep{K07} addresses a related challenge in which load distribution can change during execution. These examples motivate the use of state estimation over time and the need to test physically coupled disturbances, rather than only unseen textures or shapes.

Deformable manipulation requires evaluation beyond final task completion. A policy may accomplish a nominal goal while overstretching a garment or damaging fragile material. Useful quantities include peak and integrated force, deformation constraints, local strain where measurable, persistent contact, task time, failure recovery and object condition. The proposed SoftVTBench preprint \citep{softvtbench} is relevant because its title and survey description emphasize deformation-aware evaluation; the full benchmark protocol and reported results require primary review. A standardized suite should include variations in thickness, elasticity, friction, size and initial configuration, together with explicit allowable interactions.

\subsection{Articulated objects and latent kinematic structure}
Many daily objects contain joints whose type, axis, range and friction are unknown. For articulated tracking, the object state includes a graph of links and constraints. A relative motion may reveal a revolute or prismatic joint only after sufficient excitation, and a blocked joint can appear rigid. A tactile-informed robot can establish stable contact, infer feasible motion directions and adapt as the object moves. Vision alone may observe global displacement without resolving the contact constraint; touch may detect constraint violation without uniquely identifying the global joint topology.

Goal-driven visuo-tactile articulated manipulation \citep{K26}, Tac-Man \citep{tacman}, and proactive TacMan-Turbo \citep{tacmanturbo} illustrate alternatives involving state tracking, contact regulation and prediction. The ArtReg preprint \citep{K36} integrates registered visual and tactile point clouds within a Lie-group unscented Kalman filtering framework, according to its public abstract. It uses purposeful pushing or hold-pulling to detect articulation and a closed-loop controller for goal-driven manipulation. The publicly verified record is the November 2025 preprint; the supplied 2026 Robotics and Autonomous Systems publication status requires confirmation. These results connect physically purposeful action to structure discovery rather than merely learning a policy for a known door or drawer. A broader benchmark would vary joint type, axis, limits, damping, friction, geometry and visual conditions independently, while reporting state-tracking error and maximum interaction force.

\subsection{The industrial perspective}
Production environments create a distinct set of requirements. A model's average task success can be inadequate when process repeatability, cycle time, repairability, calibration and failure handling matter. Tactile sensors may be exposed to dust, lubricant, sharp edges, repeated high loading and temperature change. The contact pad's material can alter the assembly process and wear over time. Optical sensors, magnetic skin, resistive arrays and wrist force sensors should be compared under actual duty cycles rather than short demonstrations. A robust deployment protocol records maintenance intervals, false alarms, sensor failure, contact-force excursions and time to resume after disturbances.

There is also a distribution shift between research demonstrations and industrial tasks. The training distribution often contains diverse objects and small datasets, whereas production can involve high repetitions under tight tolerances but occasional rare anomalies. A foundation model may provide a useful prior for new variants, while a task-specific controller may remain preferable for repeatable high-bandwidth execution. Continual learning can assist process change, but online parameter updates must be qualified before entering safety-critical operation. This is a systems problem spanning mechanical design, sensing, control, machine learning and validation.

\section{Learning policies and structured control}
Imitation learning and reinforcement learning specify how a policy is trained. Transformers, diffusion and flow matching specify model parameterization or action generation. Multimodal fusion specifies how inputs are combined. These dimensions should not be treated as parallel exclusive classes. A diffusion policy can be trained from demonstrations, refined with reinforcement learning and conditioned on heterogeneous sensory histories simultaneously.

Imitation learning inherits the support of the demonstration distribution. Contact recovery is poorly identified if training contains only successful trajectories. Reinforcement learning can discover corrective actions but requires safe exploration, reliable rewards and adequate simulation. Generative policies model multiple plausible action sequences, but multiple plausible sequences need not all be physically feasible. Their inference latency must be considered alongside contact dynamics. Structured controllers offer a complementary mechanism: a predictive optimizer may evaluate future states under explicit constraints while a fast controller rejects disturbances.
\begin{table*}[t]\centering\caption{Orthogonal classification axes for tactile robot learning. A system can occupy multiple categories on each axis.}\small\begin{tabularx}{\textwidth}{p{34mm}YY}\toprule Axis & Representative alternatives & Scientific question\\\midrule
Acquisition & Passive recording, exploratory probing, task execution & How was information generated?\\
Learning & Supervised, self-supervised, imitation, reinforcement & What objective shapes the model?\\
Representation & Physical variables, latent codes, graphs, fields & What information is preserved?\\
Prediction & Observation, contact, object state, parameter belief & What consequence is forecast?\\
Action generation & Regression, diffusion, flow, optimization & How are candidate actions produced?\\
Execution & Reactive, impedance, predictive, hierarchical & How is contact regulated?\\
Transfer & Instance, technology, object, task, embodiment & What changes between training and test?\\\bottomrule\end{tabularx}\end{table*}
\subsection{Imitation, reinforcement and generative action modeling}
The learning objective, model class, modality interface and execution controller should be reported independently. Imitation learning \citep{osa} minimizes disagreement with demonstrated actions; behavior cloning estimates $p(a\mid h,g)$ for history $h$ and goal $g$. Reinforcement learning optimizes cumulative return under the interaction distribution generated by its own policy \citep{deisenroth}. Soft actor-critic \citep{sac} and PPO \citep{ppo} exemplify different optimization strategies. A diffusion or flow-matching architecture \citep{ddpm,flow} is a generative parameterization and may be trained through imitation or combined with reinforcement learning. A transformer can represent any of these objectives. These categories cannot be treated as mutually exclusive rows of a taxonomy.

A central limitation of imitation is distributional support. If experts always establish stable contact before inserting a part, a behavior-cloned policy may never observe the tactile signatures of jamming and recovery. Tactile data acquisition should deliberately include perturbations, failed contacts and corrective behavior. These must be safely collected, with force limits and human intervention where necessary. Reinforcement learning can discover corrective actions, but poorly specified reward shaping may favor excessive force, unstable strategies or exploitation of a simulation artifact. Privileged simulation state can support training of a teacher, while a deployable student must infer the relevant variables from available observations. Success of the teacher does not establish observability for the student.

Action chunking \citep{act} supports temporally coherent control, and diffusion policy \citep{diffusionpolicy} models multimodal action distributions rather than averaging distinct successful trajectories. In tactile manipulation, however, the timing of contact is uncertain, and executing an entire open-loop chunk may cause excessive forces before the next prediction. The RDP architecture \citep{rdp} uses a low-frequency latent trajectory policy and faster tactile/force refinement. The authors' project report compares inference times of 120 ms for a baseline diffusion policy, 100 ms for the slow RDP policy and less than 1 ms for the fast policy on an RTX 4090; those values are inference measurements, not sensor-to-actuator latency or guaranteed closed-loop rates. ImplicitRDP \citep{implicitrdp} and FoAR \citep{foar} illustrate related structural approaches to reactive action generation. TacDiffusion \citep{tacdiff} generates wrench-domain outputs for downstream impedance regulation. The distinction between learned wrench commands and raw joint commands matters: a physical controller provides an additional interface with explicit units and constraints.

\subsection{Structured feedback and model predictive control}
The control literature has long distinguished task planning from feedback regulation \citep{hogan,howe}. A local impedance law may define a desired mechanical response, e.g.
\begin{equation}
 f_d=K_p(x_d-x)+K_d(\dot x_d-\dot x),
\end{equation}
with stiffness and damping chosen for the task and robot. This is a simplified Cartesian relationship, not a complete stability proof. The actual interaction depends on dynamics, force limits, sampling, delays and the environment. Learned policies can produce references, gains or residual commands, but must be integrated with a controller whose operating envelope is characterized. In safety-critical settings, learned corrections should be bounded and verified against actuator and contact constraints.

Model predictive control \citep{mattingley} uses a model to evaluate candidate action sequences and replans after receiving new measurements. Physically structured approaches explicitly represent contact constraints or equilibrium; data-driven approaches learn local dynamics from observations. The latter can accommodate complex nonlinearities but may fail under unseen actions. Oller and colleagues' membrane and extrinsic contact-mode studies \citep{oller23,oller24} illustrate tactile-informed prediction and structured optimization, while tactile tool manipulation \citep{shirai} extends the contact graph beyond direct gripper--object interactions. Robust tactile servoing \citep{wangmpc} and pose-and-shear-based servoing \citep{lloyd} connect local sensory estimation to structured control. LeTac-MPC \citep{letac} combines a tactile encoder and differentiable predictive controller; its author preprint reports 25 Hz grasp regulation, a number tied to the particular implementation rather than all learned MPC methods.

Online residual learning \citep{contactmpc} can update an imperfect contact model without discarding its physical structure. In model-predictive path integral control \citep{mppi}, candidate trajectories can be evaluated through sampling and weighted updates. A predictive model's quality is limited by the distribution of actions observed during training and by the reliability of state estimates. Stability and robustness guarantees for data-driven MPC require explicit assumptions \citep{berberich}; they cannot be inferred merely from low prediction error. Combining a learned model with an optimizer does not automatically make a system safe or robust.

\begin{table*}[t]\centering\caption{Representative manipulation learning and control methods, classified by objective and execution rather than by mutually exclusive architecture labels. Secondary-source records are interpreted conservatively.}\small
\begin{tabularx}{\textwidth}{p{29mm}p{29mm}YYY}\toprule Representative method & Training / identification & Output & Feedback organization & Scope of the reported approach\\\midrule
T-DEX \citep{tdex} & Self-supervision plus demonstrations & Retrieved action & Learned visuotactile policy & Multidigit dexterous skills with play data\\
3D-ViTac \citep{vitac3d} & Demonstrations & Learned action trajectory & Spatially grounded multimodal representation & Fine-grained contact-rich manipulation\\
RDP \citep{rdp} & Demonstrations, generative modeling & Nominal chunk plus refinement & Slow planning, fast tactile/force feedback & Three contact-rich tasks in primary project description\\
TacDiffusion \citep{tacdiff} & Demonstrations, diffusion & Wrench command & Downstream impedance loop & Force-domain insertion and manipulation\\
LeTac-MPC \citep{letac} & Learned dynamics/latent state & Optimized grasp control & Receding horizon, tactile feedback & Tactile-reactive grasping\\
RoboPack \citep{robopack} & Learned recurrent dynamics & Optimized action & Tactile-informed state estimation and MPC & Nonprehensile manipulation, packing\\
Tac-Man \citep{tacman} & Structured tactile interaction & Contact-regulated trajectory & Feedback and recovery & Articulated objects without prior model\\
VT-Refine \citep{vtrefine} & Demonstrations then simulated refinement & Learned policy & Closed-loop visuo-tactile correction & Bimanual assembly\\\bottomrule\end{tabularx}\end{table*}
\begin{figure*}[t]\centering\begin{adjustbox}{max width=\textwidth}\begin{tikzpicture}[font=\small, x=1cm,y=1cm, box/.style={rounded corners=2pt,draw=navy!75,fill=navy!4,align=center,minimum height=12mm,text width=30mm,inner sep=3pt}, arr/.style={-{Stealth[length=2mm]},draw=navy!75,thick,shorten >=1pt,shorten <=1pt}, lab/.style={font=\footnotesize,align=center}, panel/.style={draw=navy!25,rounded corners=3pt,fill=navy!2}]
\node[box,draw=purple,fill=purple!8,text width=90mm,minimum height=11mm] (n0) at (0,2.3) {\textbf{Semantic / task layer}\\\footnotesize Goal, constraints, skill choice};
\node[box,draw=navy,fill=navy!8,text width=90mm,minimum height=11mm] (n1) at (0,0.6499999999999999) {\textbf{Predictive interaction layer}\\\footnotesize Candidate motion, physical forecast, receding-horizon action};
\draw[arr] (n0.south) -- (n1.north);
\node[box,draw=teal,fill=teal!8,text width=90mm,minimum height=11mm] (n2) at (0,-1.0) {\textbf{Fast contact layer}\\\footnotesize Force regulation, slip reflex, safety limits};
\draw[arr] (n1.south) -- (n2.north);
\draw[arr,draw=teal] (n2.east)--++(1.1,0)|-(n1.east);\draw[arr,draw=teal] (n1.west)--++(-1.1,0)|-(n0.west);\node[lab,text width=20mm] at (6.5,.7) {State and events};\node[lab,text width=20mm] at (-6.5,1.5) {Replanning triggers};\end{tikzpicture}\end{adjustbox}\caption{Proposed hierarchy of decision timescales for contact-rich manipulation. Semantic planning, action-conditioned prediction and local contact regulation exchange physical constraints and feedback. Timing depends on hardware; no nominal frequencies are implied by the schematic.}\end{figure*}
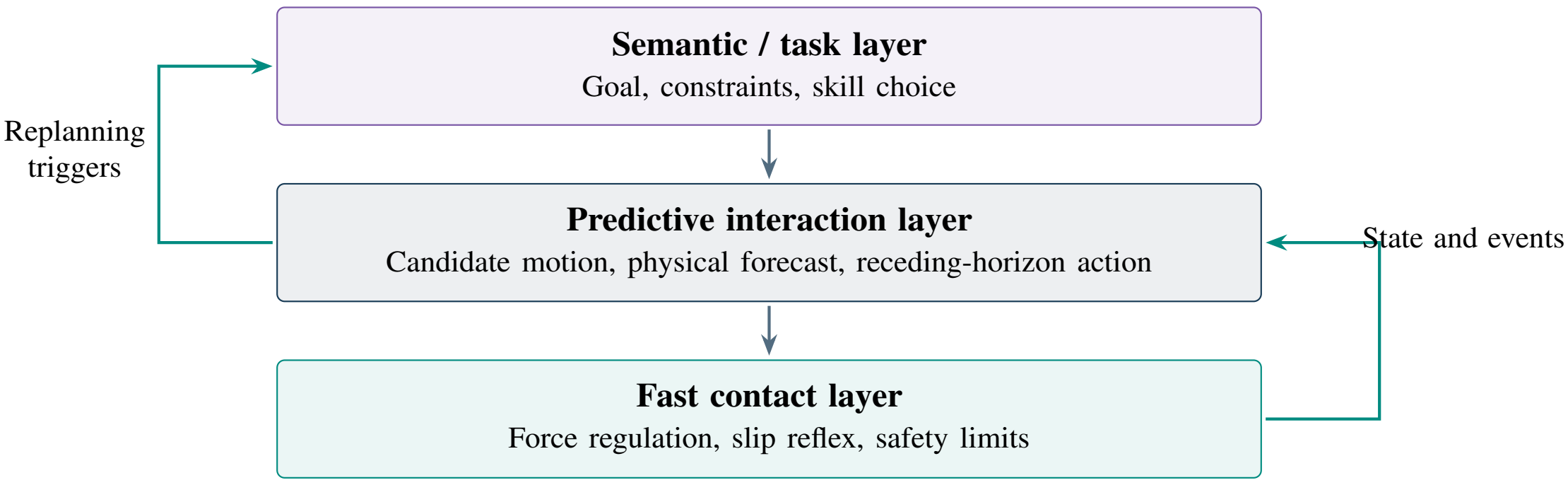

\subsection{Safety-aware learning and execution}
Contact-rich learning is constrained by physical damage and by human safety when robots share a workspace. A useful deployment architecture defines a task-specific safe set of forces, positions, velocities, contact modes and available actuator effort. A higher-level policy may propose an action, but a separate safety mechanism must reject or modify it if it violates limits. Force and pressure thresholds should reflect the object and environment; a single scalar force limit may be inadequate for distributed contact or sharp features. A learned uncertainty estimate can trigger conservative control, but it does not replace independent sensing and hardware constraints.

Evaluation should distinguish nominal success, graceful failure and unsafe failure. A robot that detects jamming, retracts and retries may be preferable to one with higher nominal success but occasional destructive actions. Report attempted and completed trials, interventions, emergency stops, force violations, recovery time and failures attributable to sensing versus planning. Such measures are especially important for comparing physically grounded models with purely semantic task planners. A model's predicted confidence should be evaluated on conditions outside its training distribution; miscalibration near failure is often more consequential than average prediction error.

\section{Foundation models for tactile Physical AI}
A tactile foundation representation is defined here as a reusable model pretrained across diverse interactions and evaluated on multiple downstream tasks. A tactile-enhanced vision-language-action policy may instead inherit a general vision-language backbone while learning a narrower tactile adapter. These descriptions need not imply equivalent generality. Sparsh and T3 learn from multiple optical tactile devices, while FTP-1 reports heterogeneous tactile data across 21 sensors and 26 sources \citep{sparsh,t3,ftp1}. These corpus descriptions are from the proceedings abstracts and project report; the underlying datasets were not independently audited. They motivate evaluating diversity of transduction, action and task, not only sample count.

A useful tactile foundation model should preserve physical information at a resolution and rate compatible with the intended downstream task. Semantic alignment can support retrieval or language-grounded instructions but may discard shear or loading history. Force-grounded alignment can preserve more mechanical information but may lose geometric or textural detail. A practical architecture could use technology-specific encoders and a shared physical state interface with uncertainty and modality availability masks. There is no reason to force all sensors into image-like representations.
\begin{figure*}[t]\centering\begin{adjustbox}{max width=\textwidth}\begin{tikzpicture}[font=\small,b/.style={draw=teal,fill=teal!7,rounded corners=2pt,minimum width=38mm,minimum height=13mm,align=center},a/.style={-{Stealth[length=2mm]},thick,draw=navy}]
\node[b] (e) {Interaction history\\and sensor metadata};
\node[b,right=9mm of e] (r) {Reusable\\representation};
\node[b,right=9mm of r,yshift=10mm] (p) {Policy\\candidate actions};
\node[b,right=9mm of r,yshift=-10mm] (w) {World model\\predicted consequences};
\draw[a] (e)--(r);\draw[a] (r.east)--++(4mm,0)|-(p.west);\draw[a] (r.east)--++(4mm,0)|-(w.west);
\draw[a,purple] (p.south)--(w.north);
\end{tikzpicture}\end{adjustbox}\caption{Proposed distinction between a reusable representation, a policy and an action-conditioned world model. The diagram is an original taxonomy, not a reproduction of any published architecture.}\end{figure*}
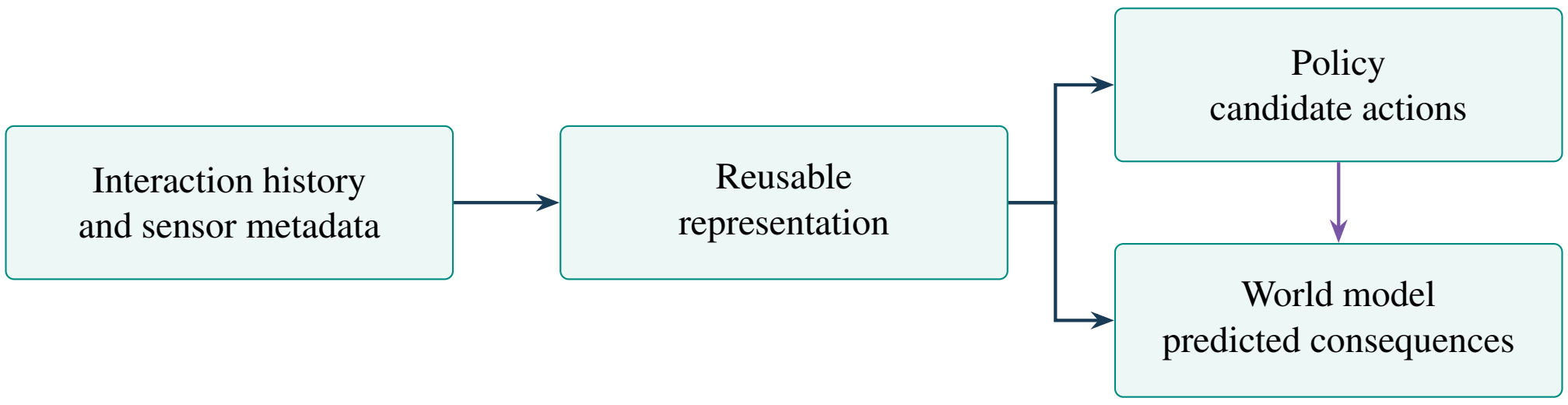
\subsection{What qualifies as a tactile foundation model?}
The term foundation model covers several different artifacts. A reusable tactile encoder is trained across diverse sensor data and is adapted to downstream tasks. A multimodal representation model aligns touch with vision, language or force. A foundation policy maps observations and goals to actions across multiple tasks and possibly embodiments. A predictive foundation model additionally learns dynamics or future observations that can support planning. These capabilities are orthogonal; one should not infer action generation or predictive reasoning from a model's name or parameter count. In this review, a model is described by the diversity of its training experience and the nature of the transfer demonstrated, rather than a fixed scale threshold.

Robot foundation policies such as RT-X \citep{openx} and flow-based vision-language-action models \citep{pi0,pi05} provide reusable semantic and action priors. Their successes do not imply that they can infer contact state from vision or language alone. Tactile integration can augment the policy at several levels: a low-level residual controller, a multimodal action head, a task-state estimator, a language-grounded physical reasoning component, or a predictive model. The level at which touch is used determines the kind of physical benefit that can be expected and the appropriate baseline.

\subsection{From optical tactile encoders to heterogeneous physical priors}
Sparsh and T3 \citep{sparsh,t3} provide large-scale optical tactile pretraining, and AnyTouch \citep{anytouch,anytouch2} addresses static and dynamic representation across optical devices. TacVerse \citep{tacverse} focuses on a cross-sensor benchmark for vision-based tactile perception. These approaches contribute to solving heterogeneity within a sensing family. The challenge of combining different transduction principles is broader: not all modalities contain an equivalent signal that can be aligned through image translation. A physically grounded model should exploit common quantities where observable and keep sensor-specific information where needed. TactX, UniForce and GenForce \citep{tactx,uniforce,genforce} are relevant to heterogeneous representations and force transfer; their final transfer protocols and sensor-family coverage require primary verification.

FTP-1 \citep{ftp1} extends the foundation-policy perspective to heterogeneous tactile data. The authors' public project report describes approximately 3,000 hours of tactile manipulation data aggregated from 26 sources and 21 distinct sensors (seven image-based, five array-based and nine state-based), and a morphology-aware tactile token interface with sensor and functional-region information. This is stronger evidence of sensor-family diversity than optical-only pretraining. Nevertheless, the dataset taxonomy mixes physical sensors with representations of contact state, so the exact hardware and measurement coverage should be extracted from the primary technical report. The reported adaptation across sensors and embodiments is not equivalent to universal zero-shot transfer. It is necessary to separate frozen encoder transfer, policy fine-tuning, calibration, target task data and complete zero-shot deployment. An early preprint's claims should be interpreted as reported evidence rather than established generality.

\subsection{Semantic and physical grounding}
Language-grounded tactile models can describe texture, hardness or material categories and retrieve prior interactions. Octopi and Octopi-1.5 \citep{octopi,octopi15} exemplify tactile-language property reasoning. OmniVTLA \citep{omnivtla} incorporates semantically aligned tactile representations in a VLA policy. TLA and VTLA \citep{tla,vtla} investigate tactile-language-action generation and insertion; Tactile-VLA \citep{tactilevla} connects touch and force-related behavior; TaF-VLA \citep{tafvla} emphasizes force-aligned representations; TacVLA \citep{tacvla} introduces contact-aware modality fusion. These methods address different aspects of the semantic--physical gap. The manuscript distinguishes their methodological descriptions from any unverified claims about quantitative performance.

The gap is fundamental. A textual instruction such as ``grasp gently'' does not determine a safe normal force without knowledge of object mass, friction, compliance and geometry. A semantic model may offer an initial prior on these properties, but actual interaction can contradict the prior. Conversely, a local physical estimate does not by itself specify the task's semantic goal. An effective interface connects semantic intent to a physical specification: a desired object motion, admissible contact modes, force and deformation bounds, and termination conditions. These constraints can be translated into actuator-level references by a body-specific controller. The model should communicate uncertainty and allow evidence from touch to revise semantic assumptions.

VLA-Touch \citep{vlatouch} illustrates a hierarchical treatment of tactile information spanning higher-level reasoning and local action refinement. The important distinction is not whether a language model emits a description of a contact, but whether its output changes a physically meaningful decision and whether the resulting action satisfies constraints. A good test holds the low-level controller constant and compares a tactile-aware semantic planner against a planner without touch, under identical perturbations and task distributions. A second test holds the planner constant and compares local tactile refinement against visual or wrench feedback alone. This decomposition identifies where touch contributes rather than attributing all gains to a monolithic model.

\begin{table*}[t]\centering\caption{Foundation-model families and evidential boundaries. P denotes a preprint record; other records are cited as published or listed in the source review, pending individual metadata checks. Optical sensor transfer should not be equated with cross-technology transfer.}\small
\begin{tabularx}{\textwidth}{p{28mm}p{30mm}YYp{37mm}}\toprule Model / work & Primary capability & Touch interface / grounding & Evidence to establish transfer & Explicit limit of interpretation\\\midrule
Sparsh \citep{sparsh} & Reusable encoder & Optical tactile images, self-supervision & Multiple downstream tactile tasks & Within optical sensor class\\
T3 \citep{t3} & Multi-sensor encoder & Optical sensor-specific adapters & Held-out sensor--task pairs & Optical devices; not arbitrary technologies\\
Sparsh-X \citep{sparshx} & Multisensory encoder & Optical, vibration, motion, pressure & Controlled modality ablation & Does not alone establish body transfer\\
Octopi \citep{octopi} (P) & Property reasoning & Touch-language mapping & Physical truth and uncertainty under interventions & Semantic outputs are not force control\\
Tactile-VLA \citep{tactilevla} (P) & Tactile-conditioned policy & Multimodal physical/force conditioning & Task and force-sensitive generalization & Policy is not necessarily a world model\\
TaF-VLA \citep{tafvla} (P) & Force-aware VLA & Force-aligned tactile features & Force calibration across sensors & Force alignment may omit other modalities\\
TacVLA \citep{tacvla} (P) & Adaptive VLA & Contact-aware fusion & Perturbations, modality loss & Gating is not calibrated uncertainty\\
OmniVTLA \citep{omnivtla} & Semantically grounded VLA & Vision--language--touch alignment & Object and instruction variation & Semantic transfer not physical identifiability\\
FTP-1 \citep{ftp1} (P) & Generalist policy prior & Image, array and state tactile inputs & Held-out sensors, platforms, adaptation budget & Fine-tuning distinct from zero shot\\
TouchWorld \citep{touchworld} (P) & Predictive and reactive policy & Predictive tactile subgoals and residual feedback & Long-horizon task and perturbation tests & Predictive subgoals not unrestricted causal dynamics\\\bottomrule\end{tabularx}\end{table*}

\subsection{Proposed physical foundation-model interface}
A physically grounded foundation model could encode sensor observations into a structured representation comprising shared contact geometry, wrench or force estimates where observable, contact modes, physical parameter beliefs, uncertainty and modality-specific residuals. Every output should carry the coordinate frame, units and validity range when those quantities are explicit. A sensor mask distinguishes absent observations from a physical zero. The representation can support different downstream heads: property inference, temporal prediction, semantic explanation, action proposal or safety monitoring. Shared latent variables should not be forced to represent quantities that cannot be observed under the available actions. A probabilistic latent state may represent alternatives instead of producing unjustified point estimates.

The corresponding pretraining corpus should record actions, timestamps, sensor geometry and calibration, robot kinematics, object identity, task goals, environment and contact outcomes. Where available, labels should include physical parameters and uncertainty in reference measurements. It should include interactions at different forces and velocities, rare contact transitions, recovery behavior and non-contact intervals. Dataset balance should be measured in terms of physical regimes as well as modalities and tasks. A million frames from a fixed sliding trajectory may be less informative for learning dynamics than fewer varied interactions. A model trained on heterogeneous data must be evaluated using splits that prevent leakage through overlapping objects, sessions, robot configurations or near-duplicate frames.
\begin{figure*}[t]\centering\begin{adjustbox}{max width=\textwidth}\begin{tikzpicture}[font=\small, x=1cm,y=1cm, box/.style={rounded corners=2pt,draw=navy!75,fill=navy!4,align=center,minimum height=12mm,text width=30mm,inner sep=3pt}, arr/.style={-{Stealth[length=2mm]},draw=navy!75,thick,shorten >=1pt,shorten <=1pt}, lab/.style={font=\footnotesize,align=center}, panel/.style={draw=navy!25,rounded corners=3pt,fill=navy!2}]
\node[box,draw=teal!75,fill=teal!7,text width=34mm] (data) at (-5.6,1.6) {Diverse interaction\\episodes};
\node[box,draw=gold!75,fill=gold!7,text width=34mm] (meta) at (-5.6,-1.1) {Action, calibration,\\embodiment metadata};
\node[box,draw=teal!75,fill=teal!7,text width=30mm] (enc) at (-1.6,1.6) {Sensor-specific\\adapters};
\node[box,draw=purple!75,fill=purple!7,text width=36mm] (shared) at (2.4,1.6) {Reusable physical\\representation};
\node[box,draw=navy!75,fill=navy!7,text width=27mm] (heads) at (6.3,1.6) {Task-specific\\prediction / control};
\node[box,draw=gold!75,fill=gold!7,text width=30mm] (cal) at (-1.6,-1.1) {Physical grounding\\and uncertainty};
\node[box,draw=teal!75,fill=teal!7,text width=36mm] (private) at (2.4,-1.1) {Private signal and\\calibration state};
\draw[arr] (data.east) -- (enc.west);
\draw[arr] (enc.east) -- (shared.west);
\draw[arr] (shared.east) -- (heads.west);
\draw[arr] (meta.east) -- (cal.west);
\draw[arr] (cal.east) -- (private.west);
\draw[arr] (cal.north) -- (enc.south);
\draw[arr] (private.north) -- (shared.south);
\end{tikzpicture}\end{adjustbox}\caption{Proposed architecture for sensor-diverse physical foundation representations. Distinct sensing families retain calibrated private information while a shared interaction interface supports reusable reasoning, prediction and control. All elements are conceptual.}\end{figure*}
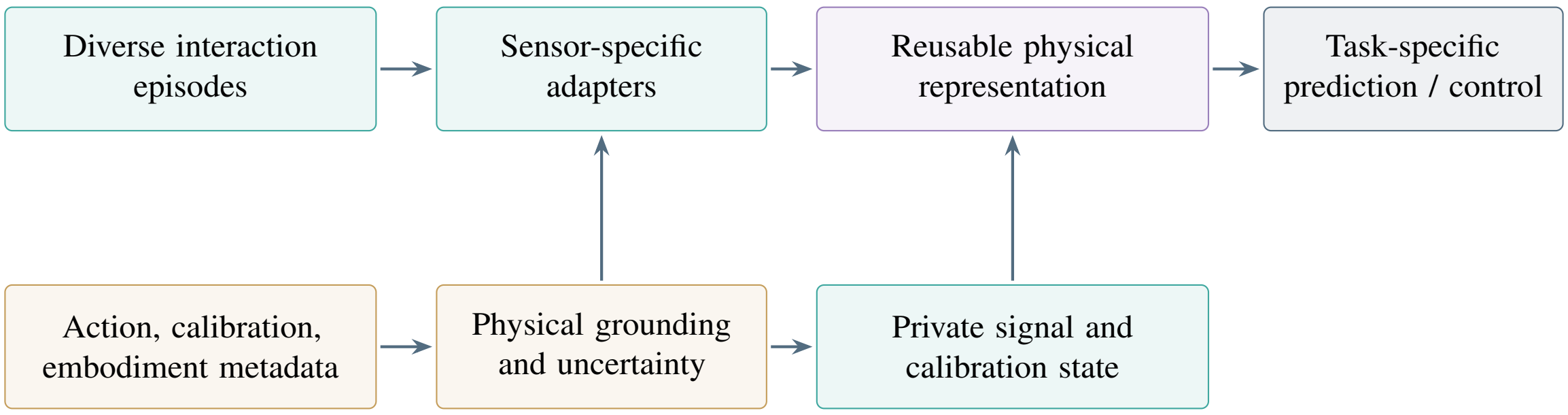

\section{World models, physical reasoning and planning}
An embodied world model predicts the consequences of actions in a state space relevant to decisions. We distinguish observation forecasting, contact-state prediction, object dynamics prediction and latent parameter inference. These capabilities are complementary but not interchangeable. A model generating future images may be useful for planning if predictions correlate with physical feasibility, yet image quality alone is insufficient evidence of this relationship.

A belief-conditioned model predicts $p(z_{t+1},y_{t+1}\mid b_t,a_t,m)$ and can support candidate action evaluation. A predictive controller selects a sequence minimizing expected task cost subject to safety and contact constraints, executes the first action and updates the belief. A learned model must be validated on actions not selected by the training policy: observational correlations under a narrow policy do not establish reliable counterfactual predictions. Interventional data and explicit physical constraints can reduce, but not eliminate, this concern. The dynamics and predictive-control systems reviewed by \citet{nazari} offer task-specific examples; the open question is which aspects of their models remain reusable across tasks and embodiments.

Foundation models and world models are orthogonal concepts. A broadly pretrained encoder may have no predictive dynamics. A highly accurate task-specific dynamics model may not be a foundation model. The desired integration is a reusable physical representation that supports action-conditioned prediction and uncertainty-aware planning, not merely a large neural network attached to a tactile input.
\subsection{World models: from dynamics learning to intervention-aware reasoning}
Learning a predictive model of the environment has a long history in system identification, model-based reinforcement learning and predictive control. PlaNet \citep{planet} is a representative example of learned stochastic latent dynamics for planning from images. In contact-rich manipulation, the key additional difficulty is that observations are generated by the robot's interactions and depend on sensor mechanics. A model that predicts visual scene evolution may fail to predict local shear, deformation, force or impending slip. A tactile-informed world model must therefore specify its prediction target, action conditioning and intended decision use. Not every predictive model needs to reconstruct all sensor streams; the choice depends on which variables are needed to select safe and effective actions.

We distinguish five levels of predictive capability. Observation-level models forecast future sensor outputs. Contact-level models predict contact location, mode, pressure or wrench. Object-level models predict pose, deformation and articulation. Parameter-level models maintain beliefs about mass, compliance, friction or dynamics. Task-level models predict success, cost or feasibility under an action sequence. Models can combine these levels, but their performance must be evaluated separately. A predictor that excels at visual realism may be poor at force estimation; a task-value model may rank candidates correctly while being unable to explain their physical consequences. A foundation world model adds the requirement of reuse across diverse tasks and conditions rather than merely predicting one local interaction.

A belief-conditioned predictive model can be written as
\begin{align}
z_t&\sim q_\phi(z_t\mid h_t,e,m),\\
z_{t+1}&\sim p_\psi(z_{t+1}\mid z_t,u_t,e),\\
y_{t+1}&\sim p_\omega(y_{t+1}\mid z_{t+1},m),\\
\hat v_{t+1}&\sim p_\nu(v_{t+1}\mid z_{t+1}),
\end{align}
where $e$ denotes embodiment, $m$ sensor configuration, $u_t$ an action with physical meaning, and $v$ a task-relevant physical variable. This formulation separates latent dynamics from transduction, enabling a model to represent different sensors observing related physical states. It is a proposed abstraction, not a claim that the state can always be recovered. The latent transition can include contact graph structure, hybrid modes, stochastic variation and slowly varying physical properties. A decoder conditioned on the sensor can forecast measurements and support active information gain; a task head can evaluate physical feasibility. If the learned latent state is insufficient, the model may predict well on familiar actions but fail under interventions.

\subsection{Action-conditioned prediction versus causal identification}
For a dataset generated by behavior policy $\pi_b$, the model learns from the joint distribution of state, observations and actions. A conditional predictor $p(y'\mid h,a)$ estimates the observed relationship between actions and outcomes. If relevant confounders are omitted from $h$ or candidate actions lie outside the behavior policy's support, this conditional need not identify the distribution of outcomes under deliberate intervention. A causal statement of interest is $p(y'\mid h,\mathrm{do}(a))$. The notation does not establish identifiability by itself. Sufficient history, randomized or varied actions where safe, consistent physical mechanisms and explicit uncertainty are useful ingredients. Repeated trials from matched initial states with different action sequences can test whether the predictor distinguishes actual intervention effects.

Consider pushing an unknown box. A model trained exclusively on successful pushes may associate a particular commanded motion with successful displacement, while an unseen friction or mass distribution causes rotation or sticking. A physically grounded model should represent plausible alternatives, seek an informative low-risk probe if needed, and update predictions after observing the result. A planner must avoid exploiting model errors by proposing unsupported actions that appear unrealistically favorable. Model uncertainty, constraints and conservative fallback policies are essential. This is especially important when models generate imagined trajectories for policy improvement or evaluation. Synthetic observations are useful only insofar as the induced physical dynamics are accurate enough for the subsequent decision.

\subsection{Task-specific tactile dynamics as foundations for general models}
RoboPack \citep{robopack} demonstrates a recurrent graph-based model that integrates tactile-informed state estimation, particle dynamics and model predictive control. The authors' project description reports about 30 minutes of real interaction data per task for nonprehensile and dense-packing experiments with a compliant Soft-Bubble sensor. The method is notable because historical interactions are used to infer latent object physics for prediction. It is an example of a task-oriented world model, not evidence that a single model transfers to arbitrary tasks and embodiments. The predictive visuo-tactile framework of \citet{K30} likewise links physical-property estimation and anticipated manipulation outcomes, with a different structured inference emphasis. LeTac-MPC, membrane manipulation and adaptive contact-implicit control \citep{letac,oller23,contactmpc} illustrate local predictive or adaptive mechanisms with explicit execution constraints.

These earlier approaches suggest useful inductive biases for foundation-scale systems: object-centric state, contact-local representations, explicit physical properties where identifiable, history-dependent filtering and receding-horizon replanning. Scaling them need not mean replacing all physical structure with a generic sequence model. A hybrid can use learned residuals for poorly modeled effects and explicit constraints for well-established mechanics. However, the physical model can be wrong too: overly restrictive assumptions about rigid bodies or quasi-static motion can impair predictions for soft or dynamic interactions. The trade-off is between general expressivity, interpretability, data efficiency and stability under distribution shift.

\subsection{Emerging visuo-tactile world models}
TouchWorld \citep{touchworld}, a July 2026 preprint, uses predictive tactile subgoals and high-frequency tactile residual refinement in a hierarchical manipulation policy. Its public abstract reports 65.0\% success in clean conditions and 53.7\% under human perturbations across six tasks, with respective improvements of 15.7 and 18.5 percentage points over the strongest baseline. These are author-reported aggregate results; the underlying denominators, confidence intervals, task-level variation and protocol must be checked before interpreting statistical significance. The architecture connects prediction and reactive control, but predictive subgoal generation is not automatically equivalent to a fully action-conditioned dynamics model that evaluates arbitrary counterfactual action sequences.

ViTacWorld \citep{vitacworld} explicitly targets action-conditioned visual and tactile forecasting and proposes to use generated rollouts for downstream policy improvement and evaluation. Its project description identifies pretraining on real and simulated trajectories and refinement using real policy rollouts. ContactWorld \citep{contactworld} and ReTouch \citep{retouch} represent emerging directions in contact-rich world models and online tactile prediction. The latter two entries are identified from the uploaded review, with primary details requiring verification. These recent systems motivate the need to distinguish two uses of a model: generating plausible futures to condition a policy and explicitly evaluating the consequences of candidate actions. Both can be valuable, but the second requires action consistency, calibrated uncertainty, and evidence that predicted differences between alternatives correspond to real physical outcomes.

\begin{table*}[t]\centering\caption{Predictive interaction models: distinguish what is predicted from how predictions are used. Examples combine multiple levels; this table does not assign universal performance scores.}\small
\begin{tabularx}{\textwidth}{p{28mm}p{33mm}YYY}\toprule Work / family & Prediction or estimation target & Use of prediction & Evidence of physical grounding & Open verification question\\\midrule
Proactive slip control \citep{nazSlip,nazSlip25} & Slip and trajectory response & Anticipatory correction & Contact event and grip regulation & Generality across grasp and sensor geometry\\
Predictive visuo-tactile inference \citep{K30} & Object-property beliefs and interaction & Active exploration and goal-driven tasks & Explicit physical parameter estimation & Beyond planar objects and tested actions\\
LeTac-MPC \citep{letac} & Latent tactile dynamics & Receding-horizon grasp control & Feedback under varied object properties & Constraint calibration and unseen disturbance regimes\\
RoboPack \citep{robopack} & Object/particle state and latent physics & MPC for packing and pushing & Historical tactile evidence and real interactions & Reuse beyond reported task families\\
TouchWorld \citep{touchworld} & Predictive tactile subgoals & Hierarchical action generation and refinement & Contact-level feedback and perturbation tests & Candidate-action consistency and uncertainty\\
ViTacWorld \citep{vitacworld} & Action-conditioned vision and touch & Synthetic rollouts and policy evaluation & Joint sensory trajectories & Real outcome fidelity for unseen interventions\\
ContactWorld / ReTouch \citep{contactworld,retouch} & Contact-rich forecasting / refinement & Predictive learning and adaptation & Emerging preprint evidence & Full protocols and independent reproduction\\\bottomrule\end{tabularx}\end{table*}
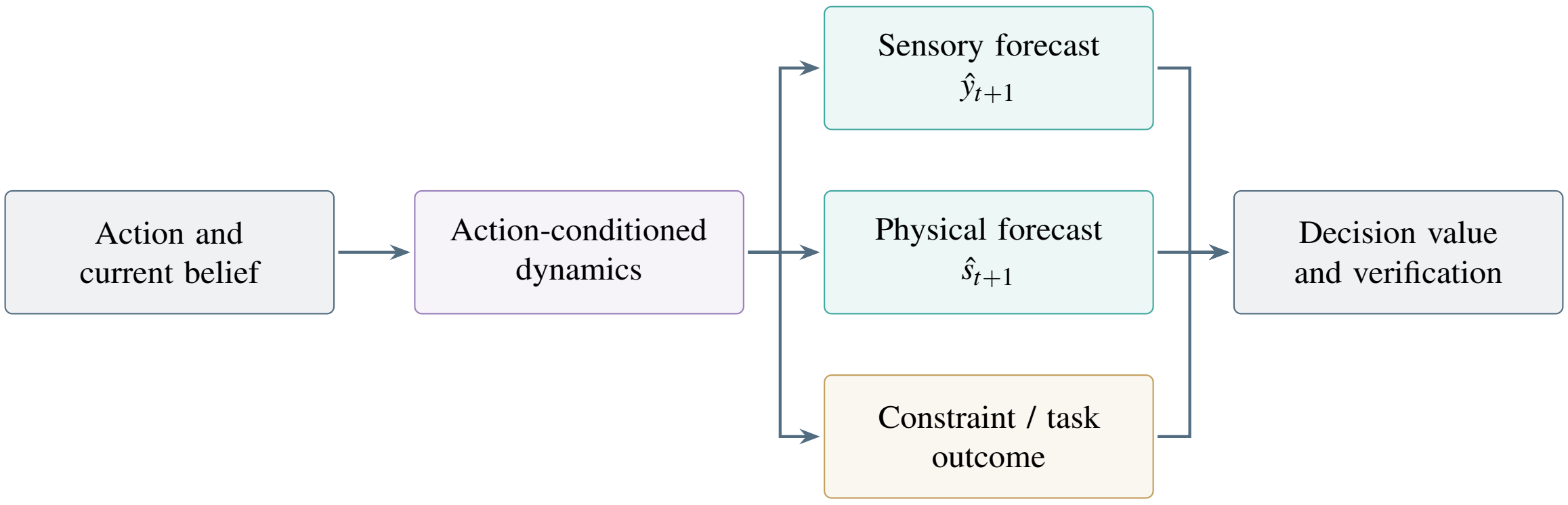
\begin{figure*}[t]\centering\begin{adjustbox}{max width=\textwidth}\begin{tikzpicture}[font=\small, x=1cm,y=1cm, box/.style={rounded corners=2pt,draw=navy!75,fill=navy!4,align=center,minimum height=12mm,text width=30mm,inner sep=3pt}, arr/.style={-{Stealth[length=2mm]},draw=navy!75,thick,shorten >=1pt,shorten <=1pt}, lab/.style={font=\footnotesize,align=center}, panel/.style={draw=navy!25,rounded corners=3pt,fill=navy!2}]
\node[box,draw=navy!75,fill=navy!7,text width=30mm] (a) at (-6,0) {Action and\\current belief};
\node[box,draw=purple!75,fill=purple!7,text width=30mm] (m) at (-2,0) {Action-conditioned\\dynamics};
\node[box,draw=teal!75,fill=teal!7,text width=30mm] (o) at (2,1.8) {Sensory forecast\\$\hat y_{t+1}$};
\node[box,draw=teal!75,fill=teal!7,text width=30mm] (s) at (2,0) {Physical forecast\\$\hat s_{t+1}$};
\node[box,draw=gold!75,fill=gold!7,text width=30mm] (r) at (2,-1.8) {Constraint / task\\outcome};
\node[box,draw=navy!75,fill=navy!7,text width=30mm] (v) at (6,0) {Decision value\\and verification};
\draw[arr] (a.east) -- (m.west);
\draw[arr] (m.east)--++(.35,0)|-(o.west);\draw[arr] (o.east)--++(.35,0)|-(v.west);
\draw[arr] (m.east)--++(.35,0)|-(s.west);\draw[arr] (s.east)--++(.35,0)|-(v.west);
\draw[arr] (m.east)--++(.35,0)|-(r.west);\draw[arr] (r.east)--++(.35,0)|-(v.west);
\end{tikzpicture}\end{adjustbox}\caption{Proposed distinction between observation prediction, physical state prediction and decision-level prediction. A world model may use multiple targets; its value is assessed through the executed action and the resulting real-world feedback.}\end{figure*}

\subsection{Belief-space planning with epistemic and pragmatic actions}
A proposed interaction-aware planner can minimize
\begin{align}
\mathcal J(A)={}&\mathbb E\left[\sum_{k=0}^{H-1}\ell(s_{t+k},a_{t+k})+\ell_T(s_{t+H})\right]\\
&-\beta\,\mathcal G(A)+\lambda\,\mathcal R(A),
\end{align}
where $\mathcal G$ is expected information value and $\mathcal R$ is a risk measure. A separate set of hard constraints may require force, deformation and joint limits to remain within acceptable bounds, or specify an explicit probability of violation under the estimated model. The cost function is a proposed formal synthesis; its effectiveness depends on the accuracy of predictive beliefs, availability of safe informative actions and feasibility of computation. It should not be interpreted as a universally optimal objective. The planner executes a short action segment, observes the actual contact response, and replans. If confidence is low or feasible actions are unavailable, it may request additional sensing, retreat or stop.

This mechanism directly connects interactive perception to world-model planning. The action is chosen not only because it is expected to achieve a goal, but also because it can reduce a consequential uncertainty. A model can select a gentle probe to estimate effective stiffness before lifting, or choose a contact that disambiguates a joint axis before moving an articulated object. When the task is well understood and disturbances are small, fast reactive control may be sufficient. The system should not invoke expensive deliberation for every contact event. A hierarchy allows an uncertainty-aware predictive module to operate at slower timescales while local feedback handles rapid transitions.

\subsection{Model validation and calibration}
World-model evaluation should include a held-out action set, one- and multi-step prediction horizons, physical quantities in calibrated units, event timing and uncertainty. Evaluation by reconstruction error alone can favor smooth, visually plausible outcomes over rare but important contact events. For predictive distributions, negative log-likelihood or proper scoring rules should complement point errors; calibration can be assessed through empirical coverage or reliability diagrams. Compare the ranking of candidate actions predicted by the model with actual task outcomes under controlled repeated trials. A useful measure is decision regret relative to the best experimentally evaluated candidate within a safe action set, with the limitations of finite candidate sampling acknowledged.

Closed-loop performance must be measured independently of open-loop forecasting. A predictive model can be inaccurate over long horizons yet useful in receding-horizon execution because feedback corrects errors. Conversely, a low-error model may be unsafe when used in an optimizer that searches outside its training distribution. Report the action support, planner constraints, adaptation mechanism and fallback strategy. Test uncertainty under sensor saturation, calibration drift, missing modalities and unexpected contact modes. These experiments would turn broad claims of world-model physical reasoning into testable scientific hypotheses.

\section{Whole-body intelligence and efficient computation}
Physical interaction is not confined to fingertips. Whole-body robots can exploit palm, forearm and environmental contacts, which requires distributed sensing, contact localization and coordination across multiple limbs. The electronic-skin and neuromorphic perspectives in \citet{K18,K17} connect this problem to local processing, event-driven computation and morphology-aware sensing. Efficient computation should be evaluated by end-to-end delay, energy and reliability, not only model parameter count.

Gesture recognition studies \citep{K28,K34} provide adjacent examples of tactile classification and edge learning, but do not establish manipulation-policy performance. Analog hardware can reduce some computational costs while introducing noise, calibration and precision constraints. A hybrid system could allocate local contact processing to efficient hardware while reserving slower global reasoning for a larger model. The scientific challenge is ensuring that information discarded locally is not required for later reasoning.
\subsection{Whole-body contact as a distributed perception problem}
Humanoid manipulation and mobile manipulation often exploit more than fingertips. Forearm and palm contact can stabilize an object; environmental surfaces can support it; multiple limbs can cooperate while carrying a large load. Each contact supplies a local signal with different sensor geometry, timing and noise. A distributed representation can model the robot and object as nodes with contact edges. Each edge stores local geometry, force or deformation estimates, contact mode, uncertainty and time. The resulting graph can be updated as contacts appear or disappear, and can support inference of load distribution and feasible motion. A wrist wrench alone cannot unambiguously locate multiple simultaneous contacts; a local skin may detect contact location but not the complete global wrench. Joint use can reduce these ambiguities.

The electronic-skin and neuromorphic literature \citep{dahiya,K05,K18,K32} addresses the scalability of the physical sensing interface. Whole-arm reactive control in clutter \citep{caroleo} provides an example of combining proximity and tactile signals in a distributed context. A general whole-body manipulation policy must distinguish deliberate supportive contacts from unexpected collisions and incorporate kinematic and dynamic constraints. Its sensing strategy may allocate high-resolution optical touch to fingertips and lower-dimensional pressure, strain or magnetic signals to body surfaces. The appropriate integration is heterogeneous and task-driven, not a uniform deployment of miniature cameras over the entire body.

\subsection{Energy, latency and local computation}
Energy efficiency is an essential constraint for mobile and humanoid robotics. Dense tactile images impose acquisition, illumination, data transfer and inference costs; arrays can also require substantial scanning and communication when distributed over a body. The relevant metric is system energy per unit of useful interaction, not encoder FLOPs alone. The discussion of neuromorphic computing and cognitive architectures in \citet{K17} and neuro-inspired electronic skin in \citet{K18} motivates event-driven, local and distributed processing. Gesture recognition with edge training and analog ReRAM \citep{K28,K34} is adjacent evidence about efficient tactile pattern processing, not a demonstrated tactile foundation policy.

A hierarchical computational design can perform low-latency contact-event detection locally, forward compact features with timestamps and uncertainty, and invoke larger models when global planning or physical inference is needed. It should retain access to richer raw measurements when a local summary discards task-relevant information. For example, a slip reflex may operate on a small number of directional channels while a slower estimator uses dense local deformation to refine object pose. This adaptive allocation can be tested using end-to-end delay, energy, data throughput, task performance and failures under resource limits. A low-power encoder that degrades physical observability is not automatically a better system.

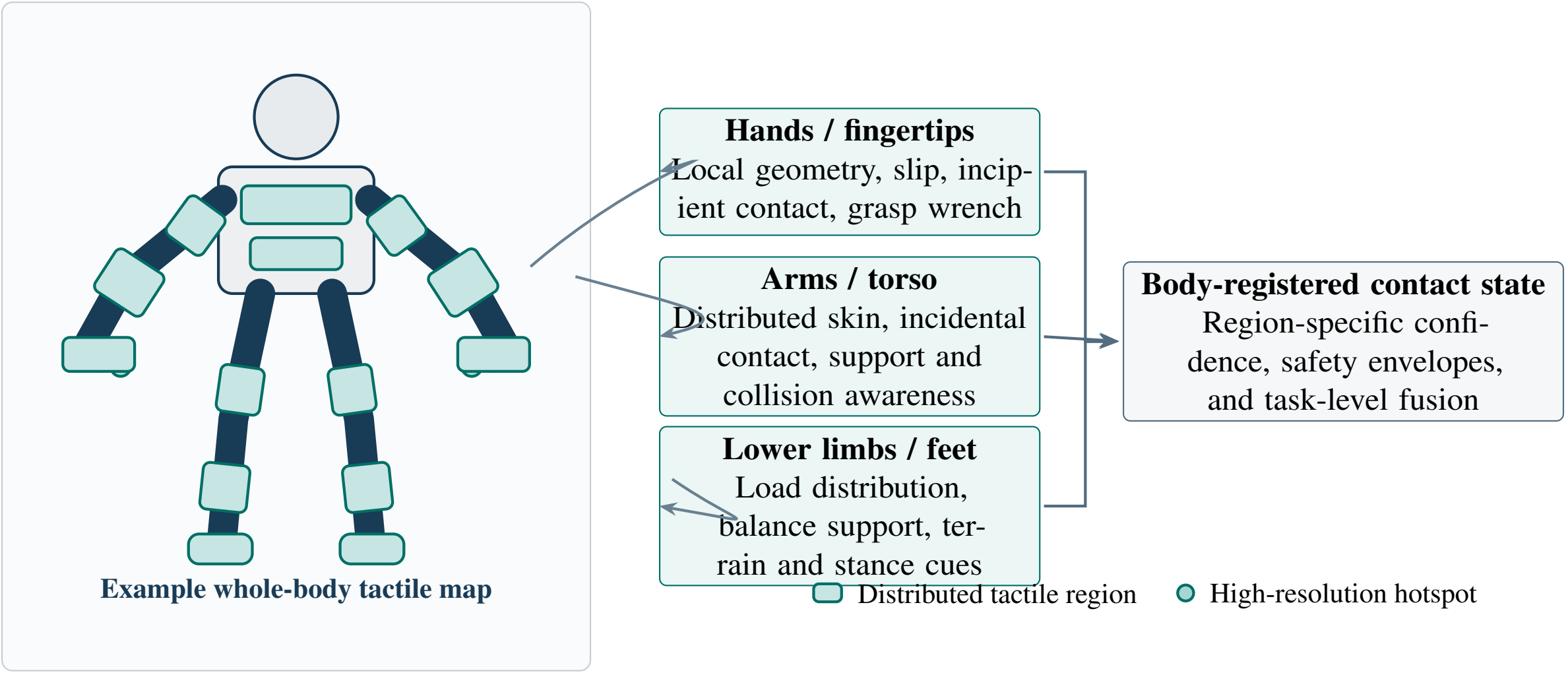
\begin{figure*}[t]\centering\begin{adjustbox}{max width=\textwidth}\begin{tikzpicture}[
  font=\small,
  x=1cm,y=1cm,
  box/.style={rounded corners=2pt,draw=navy!75,fill=navy!4,align=center,minimum height=12mm,text width=36mm,inner sep=3pt},
  arr/.style={-{Stealth[length=2mm]},draw=navy!75,thick,shorten >=1pt,shorten <=1pt},
  call/.style={-{Stealth[length=1.8mm]},draw=navy!65,thick},
  lab/.style={font=\footnotesize,align=center},
  patch/.style={draw=teal!80!black,fill=teal!22,thick,rounded corners=2pt},
  hotspot/.style={draw=teal!80!black,fill=teal!35,thick},
  silhouette/.style={draw=navy, line width=8.5pt, line cap=round},
  panel/.style={draw=navy!25,rounded corners=3pt,fill=navy!2}
]

\begin{scope}[shift={(-5.15,0)}]
  \node[panel,minimum width=5.9cm,minimum height=6.7cm,anchor=center] at (0,0.35) {};
  \draw[fill=navy!10,draw=navy,thick] (0,2.55) circle (.42);
  \draw[fill=navy!8,draw=navy,thick,rounded corners=4pt] (-.78,.78) rectangle (.78,2.05);
  \draw[silhouette] (-.74,1.72)--(-1.72,.92)--(-2.15,.15);
  \draw[silhouette] (.74,1.72)--(1.72,.92)--(2.15,.15);
  \draw[silhouette] (-.36,.78)--(-.63,-.48)--(-.75,-1.75);
  \draw[silhouette] (.36,.78)--(.63,-.48)--(.75,-1.75);

  \foreach \x/\y in {-2.16/.16,-1.96/.10,-1.76/.05,2.16/.16,1.96/.10,1.76/.05}
    {\fill[hotspot] (\x,\y) circle (.10);} 
  \draw[patch] (-2.34,.0) rectangle (-1.62,.34);
  \draw[patch] (1.62,.0) rectangle (2.34,.34);
  \draw[patch,rotate around={-33:(-1.72,.92)}] (-1.95,.67) rectangle (-1.38,1.17);
  \draw[patch,rotate around={33:(1.72,.92)}] (1.38,.67) rectangle (1.95,1.17);
  \draw[patch,rotate around={-36:(-1.02,1.47)}] (-1.23,1.23) rectangle (-.78,1.71);
  \draw[patch,rotate around={36:(1.02,1.47)}] (.78,1.23) rectangle (1.23,1.71);
  \draw[patch] (-.55,1.48) rectangle (.55,1.86);
  \draw[patch] (-.46,1.02) rectangle (.46,1.34);
  \draw[patch,rotate around={-8:(-.56,-.18)}] (-.78,-.42) rectangle (-.34,.05);
  \draw[patch,rotate around={8:(.56,-.18)}] (.34,-.42) rectangle (.78,.05);
  \draw[patch,rotate around={-6:(-.70,-1.16)}] (-.95,-1.40) rectangle (-.48,-.93);
  \draw[patch,rotate around={6:(.70,-1.16)}] (.48,-1.40) rectangle (.95,-.93);
  \draw[patch,rounded corners=3pt] (-1.08,-1.93) rectangle (-.44,-1.63);
  \draw[patch,rounded corners=3pt] (.44,-1.93) rectangle (1.08,-1.63);

  \node[lab,font=\bfseries\footnotesize,text=navy] at (0,-2.2) {Example whole-body tactile map};
\end{scope}

\node[box,draw=teal!80!black,fill=teal!8] (hand) at (0.4,2.0) {\textbf{Hands / fingertips}\\Local geometry, slip, incipient contact, grasp wrench};
\node[box,draw=teal!80!black,fill=teal!8] (body) at (0.4,0.35) {\textbf{Arms / torso}\\Distributed skin, incidental contact, support and collision awareness};
\node[box,draw=teal!80!black,fill=teal!8] (lower) at (0.4,-1.35) {\textbf{Lower limbs / feet}\\Load distribution, balance support, terrain and stance cues};
\node[box,text width=42mm,minimum height=15mm] (state) at (5.35,0.3) {\textbf{Body-registered contact state}\\Region-specific confidence, safety envelopes, and task-level fusion};

\draw[call] (-2.8,1.05) .. controls (-1.7,2.0) and (-.7,2.25) .. (hand.west);
\draw[call] (-2.35,.95) .. controls (-1.25,.65) and (-.65,.55) .. (body.west);
\draw[call] (-1.38,-1.08) .. controls (-.7,-1.55) and (-.35,-1.55) .. (lower.west);

\draw[arr] (hand.east)--++(.45,0)|-(state.west);
\draw[arr] (body.east)--(state.west);
\draw[arr] (lower.east)--++(.45,0)|-(state.west);

\node[lab,anchor=west] at (-0.1,-2.25) {\tikz\draw[patch,rounded corners=1.5pt] (0,0) rectangle (.28,.18);\; Distributed tactile region};
\node[lab,anchor=west] at (3.55,-2.25) {\tikz\fill[hotspot] (0.09,0.09) circle (.08);\; High-resolution hotspot};
\end{tikzpicture}\end{adjustbox}\caption{Original whole-body tactile co-design schematic. Different contact regions can use different sensing technologies and processing rates; local estimates are registered to body and object frames. The illustration is conceptual rather than a specific robot platform.}\end{figure*}

\section{Generalization and simulation}
Transfer must specify the held-out factors and the adaptation budget. Novel object instances are different from novel physical properties, contact sequences or tasks. Sensor replacement within a device family differs from transfer across optical, magnetic and electrical transduction. Robot-to-robot transfer requires both observation correspondence and action correspondence. Evaluation should explicitly separate these axes and test their combinations.

Simulation supplies privileged labels, safe repeated interaction and controlled variation, but contact and sensor transduction introduce model errors. Domain randomization is only useful insofar as its distribution spans meaningful physical variations. High image fidelity is not necessarily required when control depends on low-dimensional forces, but the simulated dynamics must still produce physically meaningful action consequences. Report calibration, domain adaptation, real-world trials and failure modes separately. A zero-shot transfer claim must state whether sensor calibration or target-system data were used.
\subsection{Generalization axes and compound shifts}
Generalization must be operationalized. Instance generalization holds out object instances but may preserve familiar shapes and physical properties. Property generalization holds out mass, friction, compliance or other physical ranges while controlling appearance. Skill generalization changes the task or contact sequence. Sensor-instance transfer changes hardware within a family; cross-technology transfer changes the transduction mechanism. Embodiment transfer changes morphology, kinematics or action space. Environment transfer changes supports, lighting, clutter, disturbances or task context. Each dimension can be tested independently or in combination. A system that succeeds on a novel object with familiar friction and familiar sensor is not necessarily robust to a novel friction regime and a sensor replacement at the same time.

\begin{table*}[t]\centering\caption{Proposed transfer protocol and evidence needed to substantiate each claim. No ordinal progress ratings are assigned.}\small
\begin{tabularx}{\textwidth}{p{30mm}YYp{38mm}}\toprule Axis & Training--test split & Required evidence and controls & Invalid shortcut\\\midrule
Object instance & Disjoint instances, preferably disjoint sessions & Report geometry, property ranges, trials & Adjacent frames of the same object\\
Physical property & Hold out mass/friction/compliance ranges & Reference measurements and matched geometry & Unseen appearance only\\
Skill & Hold out contact sequence or goal family & New execution task, adaptation budget & New instruction wording alone\\
Sensor instance & Separate hardware units/calibration sessions & Same task, report calibration and drift & Random sample split\\
Sensor technology & Disjoint transduction family & Comparable physical target, private missing information & Different optical form factor only\\
Embodiment & Hold out robot morphology/action space & Observation and action mapping, target data & Different camera on same robot\\
Environment & Change support, clutter, disturbance or site & Controlled physical and visual shift & Single nominal test setting\\
Compound shift & Hold out combinations of axes & Factorial or stratified analysis, report uncertainty & Pooling disparate easy conditions\\\bottomrule\end{tabularx}\end{table*}

One should distinguish zero-shot deployment from adaptation. Frozen model transfer with no target calibration is stronger in one sense but may not be the best engineering design. Few-shot transfer should report exactly how many target interactions or demonstrations are required, whether labels are provided and which model parameters are updated. Fine-tuning on a held-out task may establish useful reuse without establishing zero-shot skill generality. For sensor changes, calibration is legitimate and often essential; it should be disclosed rather than hidden in a broad zero-shot label. Cross-embodiment transfer should report coordinate transforms, action retargeting and embodiment-specific controller training.

Human-to-robot data collection interfaces can increase experience diversity. exUMI, ViTaMIn, FreeTacMan and Touch in the Wild \citep{exumi,vitamin,freetacman,touchwild} illustrate portable or robot-free interaction collection. TactAlign \citep{tactalign} addresses human-to-robot tactile alignment. The central challenge is whether the physical intervention and its consequences are consistent between the collection interface and robot embodiment. Human demonstration data may lack actuator commands, accurate forces, contact geometry or synchronized robot proprioception. Such data are valuable for priors but insufficient to identify all robot-specific dynamics. Collection should include action calibration, contact conditions and explicit mapping from recorded human behavior to executable robot actions. The general robot-data literature \citep{openx,internetvideo} motivates scale, while tactile data require additional physical context that internet video typically lacks.

\subsection{Simulation and the reality gap}
Simulation is valuable for controlled excitation, privileged state labels, efficient parallel training and exploration without damaging hardware. MuJoCo \citep{mujoco}, Isaac Gym \citep{isaac} and ManiSkill3 \citep{maniskill} illustrate general simulation infrastructure; tactile-specific systems such as TacSL \citep{tacsl} and UniVTac, TacCEl and ETac \citep{univtac,taccel,etac} target the sensing and interaction gap. Different simulation strategies approximate geometry, contact mechanics, sensor deformation and measurement formation at different levels. A photorealistic tactile image can be generated with inaccurate contact forces; a force-based simulation can be adequate for control without visually realistic images. The appropriate fidelity depends on the downstream representation and controller.

We distinguish four coupled sources of error: physics mismatch (contact and object dynamics), transduction mismatch (sensor mechanics and electrical/optical response), observation mismatch (noise, drift and rendering), and policy mismatch (changes in closed-loop behavior caused by these errors). Domain randomization attempts to cover plausible variation, but randomizing parameters independently may produce unphysical combinations. Real-to-sim tactile translation \citep{church} and bottlenecked latent reconstruction \citep{simlatent} illustrate alternative transfer strategies. Simulation fine-tuning of real-data policies \citep{vtrefine} can supply corrective contact behaviors absent from successful demonstrations. The transfer evaluation should specify what is simulated, which quantities are calibrated from real data, whether the target sensor is used during training, and how the policy performs under actual physical perturbations.

\subsection{A structured approach to sim-to-real validation}
Validation can proceed through a hierarchy of tests. First, compare individual sensor responses under known loads and geometries. Second, compare contact transition and object motion under standardized actions. Third, compare multi-step predictions from matched initial conditions. Fourth, evaluate closed-loop task behavior. Errors at each level should be analyzed rather than relying solely on final success. The simulator may be adequate for one task and inadequate for another because different physical variables matter. Training on synthetic images should be compared with training on force or latent representations at matched computation and data budgets. Sim-to-real transfer is a conditional property of a particular task and interface, not a generic binary capability of a model.

\section{Benchmarks and evidence-oriented evaluation}
We propose a matched comparison of tactile and non-tactile systems under equal training budgets, architectures where feasible, and identical task distributions. A paired difference in success probability $\Delta S=S_{\mathrm{touch}}-S_{\mathrm{base}}$ is informative only with trial counts, uncertainty intervals and descriptions of the baseline. Additional metrics should include peak force, damage, recovery rate, manipulation time and energy. Report failure categories and denominator definitions. Do not rank studies with incompatible protocols.

Prediction evaluation should include calibrated uncertainty, physical-state errors, contact transition errors and downstream decision value. A model with lower prediction error may still lead to worse manipulation if errors occur near constraint boundaries. Active exploration should be compared against random, fixed and task-driven policies under equivalent interaction budgets. Generalization should be assessed with held-out objects, properties, tasks, sensors and embodiments; report both isolated and combined shifts.
\begin{table*}[t]\centering\caption{Proposed benchmark reporting matrix; no empirical results are asserted.}\small\begin{tabularx}{\textwidth}{p{32mm}YY}\toprule Capability & Measurement & Required control\\\midrule
Physical inference & Error in physical units; uncertainty coverage & Ground truth, calibrated action protocol\\
Active exploration & Error or utility versus number of contacts & Equal time and risk budget\\
Grasping & Success, slip, peak force, damage & Matched vision/proprioception baseline\\
Dexterity & Pose error, completion, contact failures & Same objects and starting states\\
World model & Multi-step prediction and decision regret & Held-out candidate actions\\
Transfer & Performance versus adaptation budget & Explicit held-out sensor/task/robot\\
Deployment & Latency, energy, wear, recovery & Long-duration trials and failure logging\\\bottomrule\end{tabularx}\end{table*}
\subsection{Datasets: count independent physical experience, not only frames}
The available tactile corpora differ in sensing family, unit of measurement, action diversity, labels, hardware, task and degree of synchronization. Large-scale optical datasets have accelerated representation learning \citep{sparsh,t3,touchgo,tvl}, and heterogeneous policy collections such as FTP-1 \citep{ftp1} broaden the interface. Newer resources such as HapTile and TacVerse \citep{haptile,tacverse} address contact-rich demonstration data and cross-sensor optical perception. Each resource has a distinct scientific role. A dataset containing image--language pairs is not equivalent to a robot action dataset; it can support semantic alignment without identifying control dynamics. A task demonstration dataset may have many frames but little physical excitation outside successful trajectories.

\begin{table*}[t]\centering\caption{Selected publicly reported numerical evidence. Values are from the cited primary abstracts or author project pages unless explicitly marked otherwise. Metrics have different denominators and must not be used for a cross-method leaderboard.}\small
\begin{tabularx}{\textwidth}{p{31mm}p{43mm}YY}\toprule Study & Reported scale or result & Evidence represented & Comparability limitation\\\midrule
\citet{K11} & About 10\% and over 20\% discrimination accuracy improvements with one new training sample under different transfer variants & Reuse of prior tactile observations and model outputs & Percentages reported by authors; not task success or necessarily percentage points\\
\citet{calandra17} & More than 9,000 grasp trials & Multimodal grasp-outcome prediction & Specific gripper and optical sensors\\
\citet{calandra18} & About 6,450 trials & Action-conditional regrasping & Different protocol from outcome classification\\
T-DEX \citep{tdex} & 2.5 hours of play; five tasks; mean 1.7-fold performance versus vision/torque baseline & Data-efficient tactile dexterity & Ratio from authors' task aggregation; not pooled across studies\\
Sparsh \citep{sparsh} & More than 460,000 optical images; six benchmark tasks & Reusable tactile representation & Images, not independent episodes or heterogeneous technologies\\
T3 \citep{t3} & Over 3 million points, 13 optical sensors, 11 tasks & Multi-device, multitask representation & Sensor count does not equal transduction diversity\\
LeTac-MPC \citep{letac} & 25 Hz grasp controller & Implementation-specific control rate & Different from model inference or sensor sampling frequency\\
RoboPack \citep{robopack} & Average 30 minutes of real interaction data per task & Tactile-informed predictive planning & Task-specific data collection protocol\\
RDP \citep{rdp} & 100 ms slow and $<1$ ms fast inference; RTX 4090 & Two-rate action generation & Inference time, not complete control-loop latency\\
FTP-1 \citep{ftp1} & Approximately 3,000 hours, 26 sources, 21 sensors (7 image, 5 array, 9 state) & Heterogeneous pretraining & Preprint project report; not a universal zero-shot claim\\
TouchWorld \citep{touchworld} & 65.0\% clean; 53.7\% perturbed; six tasks & Predictive and reactive dexterous policy & Preprint abstract; task-level sample counts and uncertainty to verify\\\bottomrule\end{tabularx}\end{table*}

The table intentionally does not juxtapose classification accuracy and manipulation success as though they are one metric. A ratio such as 1.7-fold performance depends on the definition of the baseline and aggregation. A controller rate describes implementation timing, not task accuracy. Dataset size is a measure of available experience, not proof of generalization. A systematic quantitative synthesis would require individual study protocols, denominators, comparable outcome definitions and variance estimates. In the absence of those data, presenting exact-looking rankings would be misleading.

\subsection{Minimum metadata for interaction-rich datasets}
A useful dataset specification records object identity and physical labels where measured, sensor type and serial/calibration identifier, timestamped raw signals, robot and sensor geometry, coordinate transforms, actual executed actions and actuator state, contact mode labels where available, environment properties, task goals, safety constraints, outcomes, and intervention or recovery events. The commanded action is not always equal to executed motion; force controllers, compliance and saturation can alter it. The dataset should therefore record both references and measured trajectories. Sensor absence, saturation and dropout must be distinguished from legitimate zero observations. The calibration procedure should be retained, and any derived physical labels should identify uncertainty and assumptions.

Sampling design should avoid a common leakage problem: adjacent frames from one contact appear in both training and test. Split by episode, object, session, hardware unit or environment as appropriate. For transfer across object properties, hold out measured property combinations, not just identifiers. For predictive models, ensure the test includes action sequences not seen during training. For policy transfer, report target adaptation data separately from final evaluation trials. Datasets should contain unsuccessful and exploratory interactions, because those episodes reveal the boundaries of feasibility. Safety-relevant failures should be annotated without incentivizing dangerous data collection; controlled low-risk perturbations and simulation may supplement real trials.

\subsection{Measuring the causal contribution of touch}
The benefit of a tactile modality cannot be established by demonstrating a successful tactile-equipped robot. Compare a model using vision and proprioception with the same model family and training budget augmented by tactile information. Hold mechanics fixed where feasible, because removing a tactile pad can change compliance and friction. If a separate force/torque baseline is available, compare it to richer local touch to determine whether the latter adds information beyond net wrench. Distinguish tactile data at pretraining from tactile sensing at deployment. A model may use touch during training to learn better visual features, yet execute with vision alone. This is a valid form of cross-modal transfer, but not evidence of closed-loop tactile feedback at test time.

A factorial design can compare pretraining with or without touch and execution with or without touch. Additional ablations vary modality, action conditioning, temporal history, calibration and prediction. A paired difference in success probability is useful when trials share objects and starting configurations, but statistical analysis must account for repeated trials on the same objects and robots. Report uncertainty intervals and trial counts; independent object instances or sessions, rather than frames, may be the appropriate statistical unit. For safety outcomes, report both average and tail risk, including peak force and worst-case violations. A policy that improves mean success but causes occasional severe damage requires a different interpretation from one that improves both success and safety.

\subsection{Benchmark suite proposal}
We propose a modular benchmark comprising physical inference, active exploration, grasp stabilization, in-hand repositioning, precision assembly, deformable manipulation, articulated manipulation and whole-body contact. Each module should define controlled physical factors, sensor alternatives, allowable actions, task objectives, and outcome metrics. A sensor-specific evaluation assesses calibrated measurement quality; a sensor-agnostic task evaluation assesses the value of the information in closed-loop execution. A predictive evaluation holds out candidate actions and compares predicted outcomes with actual interventions; a generalization evaluation combines shifts in object properties, sensing and embodiment. The suite should include common easy and difficult conditions to prevent selective reporting.

\begin{table*}[t]\centering\caption{Proposed benchmark modules and experimental controls. These are recommended tests, not experiments performed in this review.}\small
\begin{tabularx}{\textwidth}{p{29mm}YYY}\toprule Module & Controlled physical factors & Primary metrics & Required comparison\\\midrule
Property inference & Load, speed, geometry, material, sensor compliance & MAE in physical units; posterior coverage & Fixed versus informative probing; calibrated reference\\
Grasp regulation & Mass, friction, disturbances, damage threshold & Drop rate, peak force, slip lead time, recovery & Touch/no touch and net-wrench baseline\\
Dexterity & Contact geometry, pose, friction, target orientation & Pose error, time, successful transitions & Matched action budget and hardware\\
Precision insertion & Tolerance, pose error, compliance, part family & Completion, jamming, force excursions & Identical gripper and initial uncertainty\\
Deformable objects & Thickness, stiffness, shape, initial fold & Task success plus deformation or damage & Vision, touch, combined, matched mechanics\\
Articulated objects & Joint type, axis, friction, limits & Pose/configuration error, task completion & Unknown model and held-out structures\\
Whole-body contact & Load, body region, multi-contact arrangement & Contact localization, load regulation, energy & Local versus distributed sensing\\
World-model planning & Held-out actions, contact modes, parameter shifts & Forecast calibration, candidate ranking, decision regret & Action-blind, reactive, analytic and learned baselines\\\bottomrule\end{tabularx}\end{table*}
\begin{figure*}[t]\centering\begin{adjustbox}{max width=\textwidth}\begin{tikzpicture}[font=\small, x=1cm,y=1cm, box/.style={rounded corners=2pt,draw=navy!75,fill=navy!4,align=center,minimum height=12mm,text width=30mm,inner sep=3pt}, arr/.style={-{Stealth[length=2mm]},draw=navy!75,thick,shorten >=1pt,shorten <=1pt}, lab/.style={font=\footnotesize,align=center}, panel/.style={draw=navy!25,rounded corners=3pt,fill=navy!2}]
\node[box,draw=teal!75,fill=teal!7,text width=30mm] (n0) at (-5.925000000000001,0) {Controlled physical\\interaction};
\node[box,draw=purple!75,fill=purple!7,text width=30mm] (n1) at (-1.975,0) {Matched sensing /\\learning ablations};
\node[box,draw=gold!75,fill=gold!7,text width=30mm] (n2) at (1.975,0) {Physical and task\\outcomes};
\node[box,draw=navy!75,fill=navy!7,text width=30mm] (n3) at (5.925000000000001,0) {Held-out transfer\\and uncertainty};
\draw[arr] (n0.east) -- (n1.west);
\draw[arr] (n1.east) -- (n2.west);
\draw[arr] (n2.east) -- (n3.west);
\node[lab,text width=145mm] at (0,-1.15) {Report trial counts, physical units, confidence intervals, failures and adaptation budget.};
\end{tikzpicture}\end{adjustbox}\caption{Proposed evidence pipeline linking controlled physical experiments, representation and predictive evaluation, closed-loop task outcomes and transfer tests. The diagram is a reporting framework, not an empirical benchmark result.}\end{figure*}
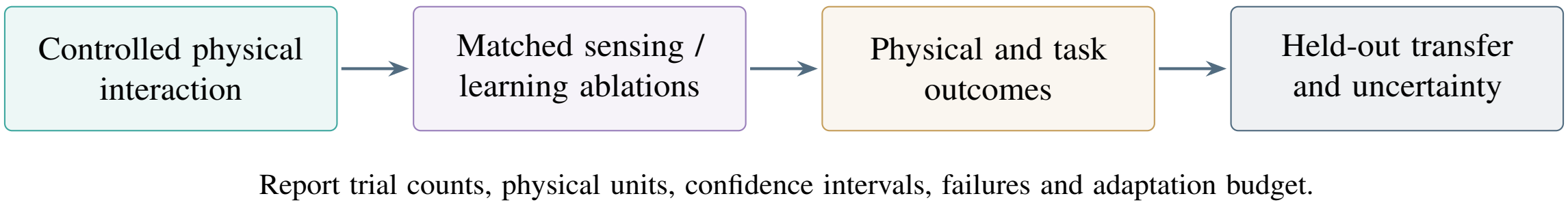

\subsection{Statistical and reproducibility considerations}
A useful study reports the distribution of outcomes rather than only a mean. For binary success, a binomial interval is appropriate only if trials can reasonably be treated as independent; repeated trials on the same object introduce dependence. Hierarchical models or bootstrap resampling at the object or session level can be more appropriate when the sample structure supports them. Force and timing outcomes often have skewed distributions; robust summaries and quantiles are useful. A baseline should be tuned fairly and evaluated under the same mechanical and data conditions. Training and evaluation details should include random seeds, model size, inference hardware, control frequency, sensor rate, preprocessing, intervention rules and failure definitions.

Reproducibility also depends on physical specifications. Provide sensor drawings or model identifiers, calibration procedures, mechanical compliance, contact surface materials and robot kinematics where possible. Record ambient conditions if they affect sensing or friction. Release synchronized raw data and processed representations when permissions allow. The claim that a method is reproducible should be supported by accessible code, data and setup details, not only a video demonstration. When comparing literature, absence of reported metrics should be marked as not reported or not extracted rather than interpreted as poor performance.

\section{Discussion and research agenda}
The review suggests four priorities. First, collect interaction-rich data with actions, contact conditions, sensing metadata, physical labels where feasible and failure trajectories. Second, develop representations that preserve task-relevant physical information without pretending that every sensor observes the same quantities. Third, connect uncertainty-aware inference and active exploration to predictive models so that a robot can choose when to acquire additional evidence. Fourth, evaluate foundation policies through constrained, closed-loop manipulation rather than static recognition alone.

The interaction-centric perspective is not an argument against optical sensors or end-to-end policies. It is an argument against universal claims unsupported by the underlying physical observability and deployment conditions. Explicit physical variables may not always be necessary if a learned latent state supports reliable decisions; nevertheless, transfer requires evidence that relevant distinctions are preserved. The most useful future systems may combine interpretable physical structure, learned residual dynamics, reusable representations and fast local controllers. These are research hypotheses rather than demonstrated superiority claims.
\subsection{An integrated research agenda for physical and embodied AI}
The field can be viewed through five linked scientific questions. What interactions make physical properties observable? What sensing mechanisms capture those properties within embodiment and resource constraints? Which representations preserve physical and semantic information across actions and sensors? How can predictions and uncertainty be used for safe manipulation decisions? Which experimental protocols demonstrate genuine generalization? These questions organize the proposed research agenda rather than assuming a single model architecture will solve every problem.

\paragraph{1. Action-conditioned physical representation learning.} Train representations using synchronized actions, contact geometry, load histories and physical supervision where available. Contrastive invariance should preserve the variables that affect future control. A model should be able to distinguish sensor-specific appearance from physical interaction state and should indicate when a physical quantity is not observable. Test this by changing load, speed, geometry and sensor conditions independently. The hypothesis is that action-aware structured representations will transfer better to unseen physical interventions than purely static embeddings; this requires experimental confirmation.

\paragraph{2. Heterogeneous tactile sensing and co-design.} Develop models that support distinct transduction families without forcing them into a common image representation. A shared physical interface should retain sensor-specific information and calibrated uncertainty. Co-design sensor placement and mechanics with the skill repertoire, rather than assuming a universal fingertip. Test optical, magnetic, capacitive, resistive, force/torque and dynamic sensing under matched contact tasks and resource budgets. Evaluate combinations of sensors for both information gain and deployment cost. The hypothesis is that heterogeneous sensing can improve coverage and robustness while reducing reliance on a single technology; the optimal combination is task-dependent.

\paragraph{3. Active and predictive physical inference.} Integrate exploration into world-model planning so that agents select safe experiments that resolve task-relevant ambiguity. Predict alternative contact outcomes, update beliefs after observing them, and adapt when predictions fail. Evaluate information gain together with task progress, time and physical risk. Include explicit tests in which visually similar objects have different properties and visually different objects share physical properties. This will expose whether a model relies on semantic appearance or actually acquires physical evidence.

\paragraph{4. Foundation models and hierarchical manipulation.} Develop reusable physical priors that connect high-level semantic reasoning with intermediate action-conditioned dynamics and fast body-specific controllers. Avoid assuming that a language model can directly regulate contact at the necessary frequency. The interface should represent physical subgoals, safety limits, contact modes and uncertainty. Test the causal contribution of each level through matched ablations. Foundation-scale training should be evaluated by adaptation efficiency and transfer under compound physical shifts, not simply the number of tasks or sensors in the corpus.

\paragraph{5. Continual embodied learning and deployment.} Maintain calibrated physical beliefs and update model components under changing sensors, surfaces, wear and tools. Detect whether discrepancies arise from sensor drift, an unexpected object property or model inadequacy. Use local event-driven computation for rapid feedback where appropriate, and larger predictive models for deliberation. Evaluate long-duration autonomy, energy, latency, calibration, maintenance, safe failure and recovery. The goal is not merely to succeed in short demonstrations, but to maintain reliable physical interaction over time.

\subsection{Proposed architecture: a physical learning loop}
A general embodied tactile agent may contain seven functional components: a task and semantic prior; heterogeneous sensing and calibration; structured physical belief estimation; an action-conditioned predictive model; an information- and risk-aware decision module; embodiment-specific control; and continual experience memory. The components need not be separate neural networks or hand-engineered modules. They express distinct computational requirements and can be jointly learned. The important property is that information flows both ways: actions generate new measurements, measurements update physical beliefs, beliefs revise predictions, and predictions guide subsequent actions. The task prior should be revised when physical evidence contradicts it. Fast feedback should enforce constraints even when higher-level predictions are wrong.

The architecture should be evaluated in stages. First demonstrate improved physical inference from controlled actions. Then show improved grasping or manipulation through the inference, relative to matched baselines. Next evaluate transfer to new properties, sensors and embodiments, distinguishing fine-tuning and zero-shot behavior. Finally evaluate deployment under sensor drift and unexpected contacts. A successful demonstration at one stage is not evidence that all subsequent stages have been solved. This phased validation is more informative than presenting a monolithic architecture as a complete solution to Physical AI.
\begin{figure*}[t]\centering\begin{adjustbox}{max width=\textwidth}\begin{tikzpicture}[font=\small, x=1cm,y=1cm, box/.style={rounded corners=2pt,draw=navy!75,fill=navy!4,align=center,minimum height=12mm,text width=30mm,inner sep=3pt}, arr/.style={-{Stealth[length=2mm]},draw=navy!75,thick,shorten >=1pt,shorten <=1pt}, lab/.style={font=\footnotesize,align=center}, panel/.style={draw=navy!25,rounded corners=3pt,fill=navy!2}]
\node[box,draw=teal!75,fill=teal!7,text width=30mm] (n0) at (-5.925000000000001,0) {Sensor and task\\co-design};
\node[box,draw=navy!75,fill=navy!7,text width=30mm] (n1) at (-1.975,0) {Active physical\\inference};
\node[box,draw=purple!75,fill=purple!7,text width=30mm] (n2) at (1.975,0) {Predictive\\interaction};
\node[box,draw=gold!75,fill=gold!7,text width=30mm] (n3) at (5.925000000000001,0) {Constrained\\execution};
\draw[arr] (n0.east) -- (n1.west);
\draw[arr] (n1.east) -- (n2.west);
\draw[arr] (n2.east) -- (n3.west);
\node[lab,text width=145mm] at (0,-1.15) {Continual physical learning links all stages through calibrated feedback and experience.};
\end{tikzpicture}\end{adjustbox}\caption{Synthesis of the proposed research program: task-dependent sensing, action-conditioned inference, predictive interaction, hierarchical execution and continual physical learning. The connections depict a proposed scientific framework, not an experimentally validated system.}\end{figure*}
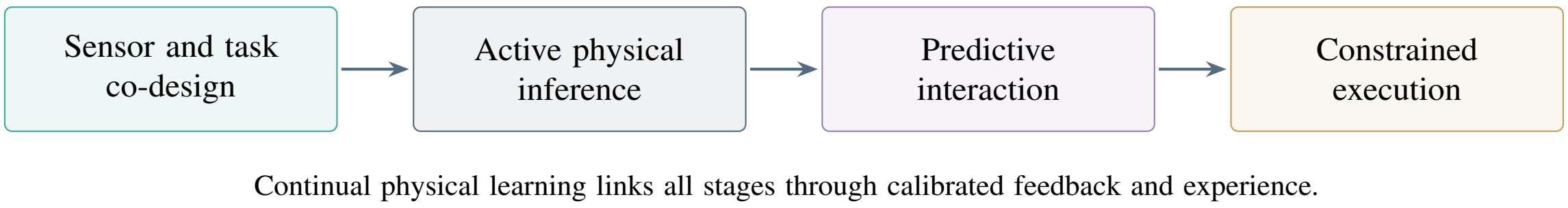

\subsection{Limitations of the present evidence base}
The field is evolving rapidly and many 2025--2026 models are represented by preprints or author project reports. The terminology of foundation models, world models, tactile transfer and Physical AI is not standardized. Model claims should be compared against explicit evaluation protocols rather than terminology alone. The corpus in this draft contains primary-record checks for selected studies and a broader bibliography derived from the supplied survey and author publication inventory. It is not a completed systematic search. Several studies require full-text extraction of exact methods, baselines, sample sizes and uncertainty. The author-publication figure plan identifies candidate source figures, but the original figure files have not all been obtained. It is inappropriate to represent this draft as a final quantitative meta-analysis or a publication-ready comprehensive survey without those checks.

\section{Conclusion}
Physical AI through touch requires the integration of embodied sensing, purposeful interaction, physical inference, predictive learning and robust execution. The action-dependent nature of tactile information makes the exploration strategy, sensing technology and robotic embodiment inseparable from the learning problem. Foundation models offer reusable representations and policies, while world models offer predictive mechanisms for evaluating physical consequences. Their value ultimately depends on whether they enable reliable grasping and manipulation across unfamiliar conditions. Progress should therefore be measured through physically grounded, sensor-diverse and uncertainty-aware closed-loop evaluation.
\section*{Publication coverage and provenance}
The supplied author bibliography is retained in the accompanying source inventory. The core research records are cited in the topical sections, including early artificial-skin research, active learning and transfer, physical inference, multimodal perception, pose tracking, neuromorphic processing and recent predictive approaches. The related automotive interaction and simulation studies \citep{X02,X04,X05} and the electrochemical sensing studies \citep{X01,X03} are recorded here for inventory completeness, but are not used as evidence for tactile grasping or manipulation. The 2017 conference presentation is consolidated with the corresponding journal article \citep{K08}; the provisional workshop record is retained separately pending verification. The bibliography does not assert that unpublished or submitted work has been accepted. The accompanying citation audit distinguishes inclusion from independent primary-source verification.

\section*{Declaration and manuscript status}
This is an author-review draft. Funding, competing interests, author approval, AI assistance disclosure, bibliographic metadata and figure permissions require confirmation before submission. The review does not report new experimental results.

\bibliographystyle{plainnat}
\bibliography{references}
\end{document}